\documentclass[10pt,twocolumn,letterpaper]{article}

\usepackage[pagenumbers]{cvpr}

\usepackage{bibunits}
\defaultbibliographystyle{ieeenat_fullname}
\defaultbibliography{main}

\definecolor{cvprblue}{rgb}{0.21,0.49,0.74}
\usepackage[breaklinks,colorlinks,allcolors=cvprblue]{hyperref}

\usepackage{multirow}
\usepackage{booktabs}
\usepackage{tabularx}
\usepackage{tikz}
\usepackage{graphicx}

\makeatletter
\newcommand{\paragrapht}{\@startsection{paragraph}{4}{\z@}%
  {0pt}
  {-1em}%
  {\normalfont\normalsize\bfseries}}
\makeatother

\definecolor{HeatLow}{HTML}{FFFFFF}
\definecolor{HeatMid}{HTML}{E7DDF4}
\definecolor{HeatHigh}{HTML}{D2C5EA}
\definecolor{HeatText}{HTML}{202020}

\newcommand{\HeatCell}[1]{\tikz[baseline=(v.base)]{
    \ifdim #1pt<50pt
        \pgfmathsetmacro{\mix}{2*(#1)}
        \colorlet{HeatFill}{HeatMid!\mix!HeatLow}
    \else
        \pgfmathsetmacro{\mix}{2*(#1-50)}
        \colorlet{HeatFill}{HeatHigh!\mix!HeatMid}
    \fi
    \ifdim #1pt=0pt
        \colorlet{HeatFill}{white}
    \fi
    \node[
        draw=white,
        line width=0.35pt,
        fill=HeatFill,
        text=HeatText,
        minimum width=\dimexpr\linewidth-0.4pt\relax,
        minimum height=1em,
        inner sep=0pt,
        outer sep=0pt
    ] (v) {\strut #1};
}}

\providecommand{\blfootnote}[1]{%
  \begingroup
  \renewcommand{\thefootnote}{}%
  \footnote{#1}%
  \addtocounter{footnote}{-1}%
  \endgroup
}

\newcommand{\supp}[1]{Supp.~\textcolor{cvprblue}{#1}}

\title{Track Action Model: Repurposing a 3D Point Tracker\\ as a Generalizable Manipulation Policy}

\author{
Jini Yang$^{1}$\qquad
Chenglin Cui$^{2}$\qquad
Seungryong Kim$^{1\dagger}$\qquad
Changjae Oh$^{2\dagger}$\qquad\\[10pt]
KAIST AI$^1$ \qquad Queen Mary University of London$^2$\\[10pt]
Project page: \url{https://cvlab-kaist.github.io/TAM}
}

\begin{document}


\begin{bibunit}

\maketitle
\blfootnote{$^{\dagger}$\,Co-corresponding authors.}

\begin{abstract}
We present Track Action Model (TAM), which repurposes a pretrained video-diffusion 3D point tracker into a manipulation policy.
From a single RGB-D observation and an instruction, TAM forecasts dense 3D scene motion anchored to the initial scene, and its action head reads these motion latents at task-relevant points to predict a complete sequence of robot poses and gripper commands.
Trained only on synthetic data, TAM transfers zero-shot to real-world tasks with occlusion, distractors, and pouring, outperforming a video-generation pipeline and a simulation-trained VLM-based policy.
With ten demonstrations, it learns new tasks and adapts to layouts where all baselines fail.
Keeping dense track supervision during action learning improves both forecasting accuracy and task success.
Our code and dataset will be publicly released.
\end{abstract}
\section{Introduction}
\label{sec:intro}
Generalization across environments and domains remains a central challenge in robotic manipulation~\cite{intelligence2025pi_, lin2025data, khazatsky2024droid, deshpande2026molmob0t, xie2024decomposing}.
To perform an instruction, a robot must interpret its observation to identify task-relevant scene elements and connect their initial spatial configuration to the motion and robot actions required to achieve the goal.
Learning to connect scene understanding with appropriate behavior across environments requires demonstrations that pair diverse observations with suitable robot actions, but acquiring such data at scale is difficult, motivating the transfer of knowledge from large-scale visual pretraining to robot control.

Pretrained vision-language models support semantic understanding and instruction grounding~\cite{brohan2023rt, kim2024openvla}, while video generation models can predict future interactions from an initial observation~\cite{hu2024video, shen2026videovla, li2026novaflow, dharmarajan2026dream2flow}. Recent efforts to apply these capabilities to robotic manipulation use these predicted observations or their internal latents to guide action generation~\cite{hu2024video, pai2025mimic}, and joint prediction of future states and actions couples both learning objectives within a shared representation~\cite{shen2026videovla, ye2026world}.
However, using RGB prediction to guide action learning also involves modeling appearance alongside motion, while visual plausibility does not ensure the geometric or physical consistency required for execution~\cite{bansal2026videophy, han2026geometric}.
This motivates a representation that explicitly connects \textit{anticipated scene motion} to the geometry from which the robot acts.
 
3D point trajectories connect future motion to initial scene geometry without reconstructing future RGB appearance, supporting geometric supervision and motion-conditioned action generation~\cite{kim2026pri4r, hung20263pointr, lee2026mu_0}.
However, this does not by itself make the correspondence between initial geometry and future motion explicit in the action readout.
We aim to pair motion latents with their initial geometry so that predicted actions reflect changes in scene layout.
TrackCraft3R~\cite{nam2026trackcraft3r} offers a suitable foundation by transferring the spatiotemporal priors of a pretrained video diffusion transformer to reference-anchored 3D tracking.
Its attention connects initial RGB appearance and 3D geometry to motion across an observed video, so its latents stay aligned with the initial scene.

We introduce \textbf{Track Action Model (TAM)}, which repurposes this video diffusion-based 3D tracker~\cite{nam2026trackcraft3r} to jointly forecast scene motion and robot actions from an initial RGB-D observation and a language instruction.
TAM retains the reference-anchored structure, so its forecast motion latents remain aligned with the initial scene.
Our action head reads these latents together with the corresponding initial 3D geometry and their spatial relationships to the robot, using the initial robot state to predict robot poses and gripper commands.
Both dense trajectories and a complete action sequence are decoded directly from the shared forecast latents in a single forward pass.

Action supervision propagates through this readout into the shared forecast latents, which are jointly trained with dense track supervision.
The track objective remains active throughout action learning, so the representation continues to model scene motion as it is adapted for robot control.
For manipulation pretraining, we use 40,000 synthetic demonstrations with precise, spatially and temporally aligned robot actions and dense 3D tracks.
These paired targets connect the evolution of scene geometry with the corresponding robot actions, allowing both objectives to supervise the same interaction. 

We evaluate whether the learned connection between scene motion and robot behavior extends beyond the synthetic training environments.
In zero-shot real-world tests, TAM handles occlusion and visual distractors while coordinating object transport and rotation.
This ability to adapt behavior to the scene also extends to new tasks learned from only ten real-world demonstrations.
TAM performs these tasks even in layouts very different from the demonstrations, with both predicted tracks and robot actions adapting to the changed object positions and orientations.

Our contributions are as follows:
\begin{itemize}
    \item We introduce TAM, which turns a video diffusion-based 3D tracker into a manipulation policy through joint motion forecasting and action learning.
    \item We propose a reference-based action readout that pairs motion latents with initial scene geometry and robot state.
    \item We demonstrate zero-shot real-world transfer and few-shot spatial generalization. For pretraining, we generate 40,000 synthetic demonstrations with aligned dense 3D tracks and actions.
\end{itemize}
\section{Related Works}
\label{sec:related_works}

\subsection{Generalizable Manipulation Policies}

Generalist manipulation policies combine visual and language pretraining with robot action learning to support generalization across tasks and environments~\cite{brohan2023rt, intelligence2025pi_}.
Large robot datasets broaden the experience available for this learning~\cite{team2024octo}, while synthetic training provides another route to diverse experience and real-world transfer~\cite{mandlekar2023mimicgen, deshpande2026molmob0t}.
Alongside data diversity, explicit geometry helps connect scene observations to spatial actions.
SpatialVLA incorporates 3D information into vision-language-action learning~\cite{qu2025spatialvla}, and DP3 extends diffusion-based policies~\cite{chi2025diffusion} with point-cloud representations for generalization from limited demonstrations~\cite{ze20243d}.

\subsection{Video Pretraining for Robot Control}

Video models connect anticipated scene evolution to robot behavior through either generated plans or learned predictive representations.
Generated videos can be translated into actions through inverse dynamics~\cite{du2023learning}, or through 3D motion extraction and downstream control, as in NovaFlow~\cite{li2026novaflow} and Dream2Flow~\cite{dharmarajan2026dream2flow}.
VPP~\cite{hu2024video} and mimic-video~\cite{pai2025mimic} use internal video representations without full RGB reconstruction.
DreamZero~\cite{ye2026world} jointly predicts video and actions, while Fast-WAM~\cite{yuan2026fast} retains video supervision but omits future-video generation at inference.

\subsection{3D Point Trajectories for Manipulation}
ATM~\cite{wen2023any}, Track2Act~\cite{bharadhwaj2024track2act}, and Im2Flow2Act~\cite{xu2024flow} use predicted image point trajectories or object flow to guide robot manipulation. 3D point trajectories provide a geometric interface between anticipated interactions and robot control~\cite{yuan2024general, zhi20253dflowaction}. This representation can supervise policy learning, as in Pri4R~\cite{kim2026pri4r} through privileged future point-track prediction, or condition action generation through predicted motion. 3PoinTr~\cite{hung20263pointr} compresses predicted tracks into plan tokens for a downstream policy, while $\mu_0$~\cite{lee2026mu_0} supplies representations from a frozen interaction-trace model to action experts. A related foundation comes from dense tracking, where TrackCraft3R~\cite{nam2026trackcraft3r} repurposes a video diffusion transformer to follow initial scene points across observed frames. MotionForesight~\cite{bharadhwaj2026motionforesight} uses a short history of observed frames to model subsequent 3D object motion. 
\section{Method}
\label{sec:method}
\begin{figure*}[t]
    \centering
    \includegraphics[width=\textwidth]{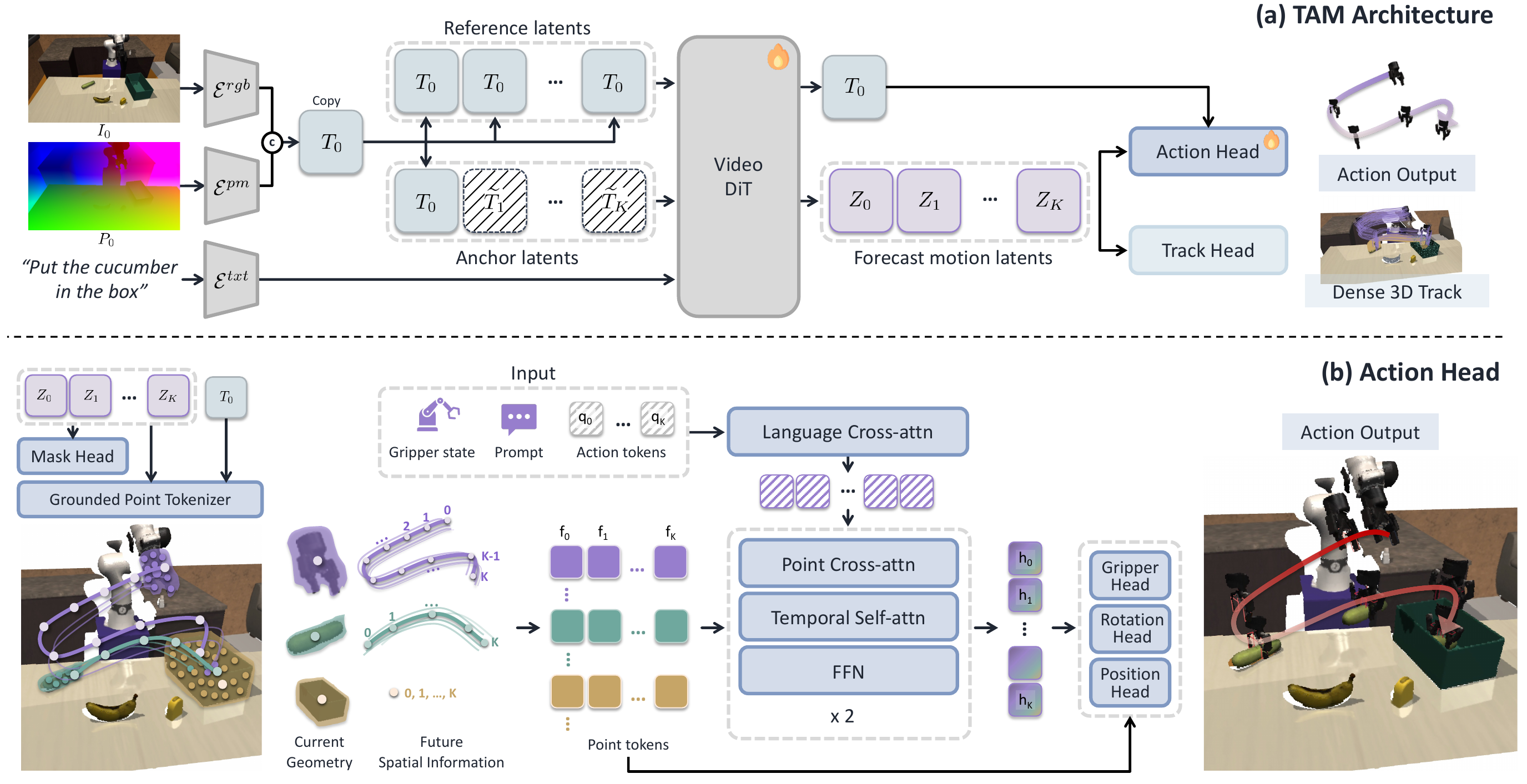}\vspace{-5pt}
    \caption{
        \textbf{Overview of Track Action Model (TAM).}
        \textbf{(a)} TAM adapts a video DiT-based pretrained 3D tracker using the initial scene latent $T_0$ as a reference and learnable latents $\widetilde{T}_k$ in place of future observations.
        Conditioned on the instruction, it forecasts motion latents $Z_k$ shared by the track and action heads.
        \textbf{(b)} The action head pairs these motion latents with initial geometry at corresponding object, destination, and gripper points to construct point tokens.
        Action queries conditioned on the instruction and initial robot state aggregate these tokens through point cross-attention and temporal self-attention to predict TCP poses and gripper commands.
    }\vspace{-10pt}
    \label{fig:architecture}
\end{figure*}

Given an initial RGB-D observation $(I_0,D_0)$ and an instruction $\ell$, TAM forecasts dense scene motion and predicts robot actions from a shared representation.
The initial robot state $s_0$ additionally conditions action prediction.
We back-project $D_0$ into the pointmap $P_0$ and express scene geometry and robot poses in the coordinate frame of $I_0$.
Throughout this section, current geometry refers to the geometry in $P_0$ at frame $0$.
The sequence contains $K+1$ frames indexed by $k=0,\ldots,K$, with frame $0$ providing the reference for future predictions. These indices span the full task horizon and do not imply uniform temporal spacing.

\subsection{Preliminaries: 3D Tracking from Video Diffusion Models}
\label{sec:preliminaries}

Video diffusion transformer (DiT) based 3D tracker~\cite{nam2026trackcraft3r} repurposes a pretrained video DiT for feed-forward dense 3D tracking.
Given an input sequence $\{(I_k,P_k)\}_{k=0}^{K}$, let $T_k$ denote the concatenation of $\mathcal{E}^{\mathrm{rgb}}(I_k)$ and $\mathcal{E}^{\mathrm{pm}}(P_k)$.
The reference latents are formed by repeating $T_0$ from the first frame across all $K+1$ frames.
The anchor latents comprise $T_0$ and the future-frame latents $T_1,\ldots,T_K$ supplied by the input video and paired point maps.

Temporal RoPE assigns each reference copy the index of its target frame $k$, aligning it with the corresponding anchor latent $T_k$.
Spatiotemporal attention in the video DiT then associates the initial scene content with appearance and geometry in the future frames.
The backbone jointly processes the reference and anchor latents to produce
\begin{equation}
    \{Z_k\}_{k=0}^{K}
    =
    \mathcal{F}_{\theta}\!\left(
        T_0,T_1,\ldots,T_K
    \right).
    \label{eq:tracking_backbone}
\end{equation}

Each $Z_k$ encodes displacement and visibility information for the initial scene points at frame $k$, preserving their reference spatial correspondence.
The track head decodes $\{Z_k\}_{k=0}^{K}$ into displacement and visibility sequences.
Adding the decoded displacements to $P_0$ yields dense 3D trajectories that follow the same initial scene points across the sequence.

\subsection{Language-Conditioned Motion Forecasting}
\label{sec:motion_forecasting}

We repurpose this reference-anchored 3D tracker for robot manipulation by using its internal motion representation for action prediction.
To do so, we first adapt the tracker to forecast task-conditioned motion from a single initial RGB-D observation, as illustrated in Figure~\ref{fig:architecture}(a).

\paragrapht{Forecasting from the initial scene.}
TrackCraft3R~\cite{nam2026trackcraft3r} constructs its future-frame anchor latents $T_1,\ldots,T_K$ from the input video, but TAM receives only $(I_0,P_0)$.
We therefore replace these anchor latents with learnable future latents $\widetilde{T}_1,\ldots,\widetilde{T}_K$, while retaining the reference latents formed from $T_0$.
These learnable latents serve as trainable inputs to the video DiT, which forecasts motion from the appearance and geometry encoded in $T_0$.

To forecast the motion needed to carry out $\ell$, we encode the instruction as $L=\mathcal{E}^{\mathrm{txt}}(\ell)$ and condition the video DiT through language cross-attention.
We initialize the forecasting backbone $\widetilde{\mathcal{F}}_{\theta}$ from TrackCraft3R and obtain
\begin{equation}
    \{Z_k\}_{k=0}^{K}
    =
    \widetilde{\mathcal{F}}_{\theta}\!\left(
        T_0,\widetilde{T}_1,\ldots,\widetilde{T}_K,L
    \right).
    \label{eq:motion_forecasting}
\end{equation}
The resulting $\{Z_k\}_{k=0}^{K}$ encode the scene motion predicted for carrying out $\ell$ from the initial observation.

\paragrapht{Shared representations for motion and action.}
The forecast describes the anticipated interaction through the motion of points throughout the initial scene.
Reference correspondence keeps these future motion latents associated with the geometry in $P_0$, providing a common spatial basis for trajectory and action prediction.
The original track head decodes future scene motion from $\{Z_k\}_{k=0}^{K}$ as dense 3D displacements relative to $P_0$.
The action head extends this reference-based formulation to robot control by combining the shared forecast latents with the pointmap component of $T_0$ and the coordinates in $P_0$.
Together with $s_0$, these inputs provide the motion and geometric context for predicting tool center point (TCP) motion and gripper actuation.
\subsection{Motion-Conditioned Action Decoding}
\label{sec:action_decoding}

\paragrapht{Reference-aligned point tokens.}
Figure~\ref{fig:architecture}(b) illustrates how the action head combines the forecast latents with current geometry and the initial robot state to construct point tokens, aggregate them through attention, and predict robot actions.
To generate actions with $\{Z_k\}_{k=0}^{K}$, the action head must interpret the forecast relative to current geometry and the initial robot state $s_0$.
To focus this readout on the task specified by $\ell$, a mask head reads $\{Z_k\}_{k=0}^{K}$ and predicts object, destination, and gripper masks for the initial scene.
A grounded point tokenizer uses these masks to select points from $P_0$ and establish their reference locations.
Each selected point $i$ has a 3D position $\mathbf{x}_i$ in $P_0$ and a group label $c_i\in\{\mathrm{obj},\mathrm{dst},\mathrm{grp}\}$.

For each point $i$, the tokenizer samples $Z_k[i]$ at its reference location.
We refer to this sampled latent as future spatial information, which encodes the predicted displacement and visibility of the point at frame $k$.
The tokenizer also samples the pointmap component of $T_0$ at the same reference location and computes the offsets of $\mathbf{x}_i$ from the initial TCP position in $s_0$ and the center of group $c_i$.
These inputs provide current geometry that describes the point in relation to the robot and its group.
The tokenizer combines current geometry and future spatial information through a learned projection and adds a group embedding $\mathbf{e}_{c_i}$ to produce the point token $\mathbf{f}_{k,i}$.
The group embedding distinguishes the roles of object, destination, and gripper points.
For each point $i$, current geometry remains fixed across prediction frames, while future spatial information varies with $k$.

\paragrapht{Motion-conditioned attention.}
We denote the point tokens at frame $k$ by $\mathbf{f}_k$.
To convert them into an action, we construct a task-conditioned action query $\mathbf{q}_k$.
We first condition a learnable action token on the initial robot state $s_0$.
The token then attends to the language latents $L$ through language cross-attention to form $\mathbf{q}_k$, combining the instruction with the initial robot state.

Each $\mathbf{q}_k$ reads $\mathbf{f}_k$ through point cross-attention:
\begin{equation}
    \mathbf{q}_k
    \leftarrow
    \mathbf{q}_k
    +
    \operatorname{CrossAttn}\!\left(
        \mathbf{q}_k,\mathbf{f}_k
    \right).
    \label{eq:action_cross_attention}
\end{equation}
The point tokens provide keys and values, allowing the query to aggregate future spatial information and current geometry using the robot and instruction context encoded in $\mathbf{q}_k$.
Self-attention across the action queries then integrates information from different prediction frames, giving each action access to the progression of the full interaction.
The resulting action latent $\mathbf{h}_k$ is used to predict the TCP pose and gripper command at frame $k$.

\paragrapht{Reference-based action prediction.}
A learned scorer uses $\mathbf{h}_k$ and $\mathbf{f}_k$ to assign normalized weights to the initial scene points.
We compute the weighted average of their 3D positions and add an offset predicted from $\mathbf{h}_k$ to obtain the TCP target position.
This follows the reference-based prediction used for tracking.

Separate rotation and gripper heads read the same $\mathbf{h}_k$.
The rotation head predicts how the TCP should rotate from its initial orientation $R_0$.
It outputs a six-dimensional representation of this change and converts it into a relative rotation matrix $\Delta R_k$.
The gripper head predicts a closure logit from $\mathbf{h}_k$.
The orientation and gripper outputs are
\begin{equation}
    \begin{aligned}
        \hat{R}_k
        &= \Delta R_k R_0,\\
        \hat{g}_k
        &= \operatorname{sigmoid}\!\left(
            \operatorname{GripperHead}(\mathbf{h}_k)
        \right).
    \end{aligned}
    \label{eq:rotation_gripper}
\end{equation}
Here, $\hat{g}_k$ is the probability of closing the gripper at frame $k$.
Together, the three heads produce
$\hat{a}_k=(\hat{\mathbf{p}}_k,\hat{R}_k,\hat{g}_k)$,
where $\hat{\mathbf{p}}_k$ denotes the predicted TCP position.

\subsection{Joint Track and Action Learning}
\label{sec:joint_learning}

We jointly train the shared forecast to describe scene motion and support the robot actions associated with that motion.
The training objective combines aligned trajectory and action targets with supervision for task grounding:
\begin{equation}
    \begin{aligned}
        \mathcal{L}
        ={}&
        \lambda_{\mathrm{trk}}\mathcal{L}_{\mathrm{trk}}
        +
        \lambda_{\mathrm{act}}\mathcal{L}_{\mathrm{act}}\\
        &+
        \lambda_{\mathrm{ground}}\mathcal{L}_{\mathrm{ground}}.
    \end{aligned}
    \label{eq:joint_objective}
\end{equation}

The track objective $\mathcal{L}_{\mathrm{trk}}$ supervises the displacement and visibility outputs of the track head.
The action objective $\mathcal{L}_{\mathrm{act}}$ supervises the TCP position, orientation, and gripper outputs.
The grounding objective $\mathcal{L}_{\mathrm{ground}}$ supervises the task masks and language grounding used to select relevant scene points. Loss definitions and weights are in \supp{B}.

Track and action supervision both update the shared forecasting representation through $\{Z_k\}_{k=0}^{K}$.
The track objective constrains these latents to represent the motion of the initial scene points, while the action objective adapts them to the TCP pose and gripper predictions required for control.
Joint optimization therefore trains the motion representation for both dense trajectory prediction and action prediction.

\subsection{Synthetic Training Data}
\label{sec:synthetic_data}
\begin{figure}[t!]
    \centering
    \includegraphics[width=\linewidth]{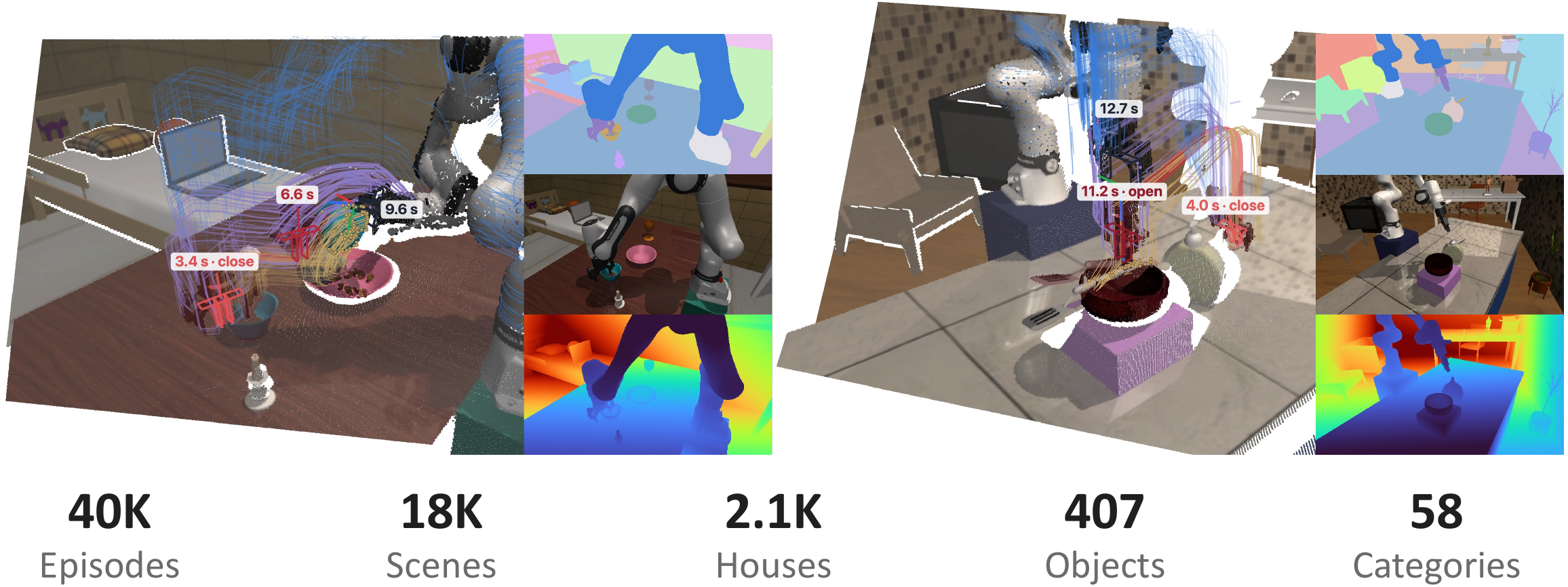}\vspace{-5pt}
\caption{
    \textbf{Synthetic training data.}
    Representative scenes with ground-truth 3D tracks of object and robot surfaces, aligned with TCP poses and gripper commands.}\vspace{-15pt}
    \label{fig:synthetic_data}
\end{figure}
\begin{figure*}[!t]
    \centering
    \includegraphics[width=\linewidth]{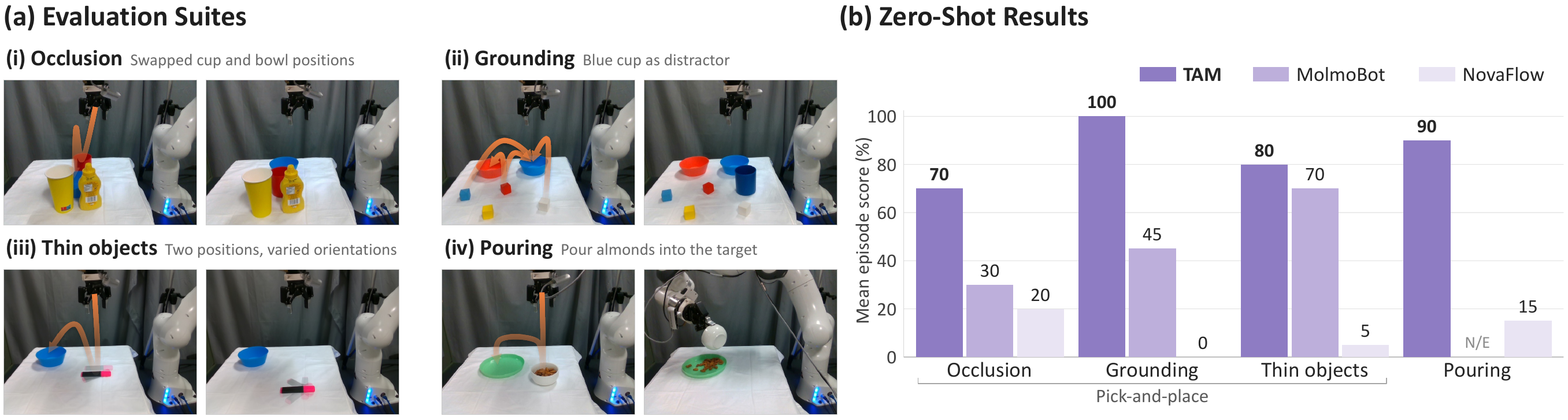}\vspace{-10pt}
    \caption{
        \textbf{Zero-shot real-world evaluation.}
        All methods are evaluated without training on real-world demonstrations of the test tasks.
        \textbf{(a)} Experimental setups for each suite.
        \textbf{(b)} Mean episode scores (\%) over 10 trials per method per suite, with partial successes receiving half credit. For the pouring task, MolmoBot~\cite{deshpande2026molmob0t} is not evaluated, as its manipulation training data do not include pouring.
        Success and partial-success criteria are in \supp{D}.
        }\vspace{-15pt}
    \label{fig:zero-shot_graph}
\end{figure*}

To support joint track and action training, we generate synthetic manipulation episodes in MuJoCo~\cite{todorov2012mujoco}, pairing dense 3D scene trajectories with robot actions from the same execution.
Using MolmoSpaces~\cite{kim2026molmospaces} assets and a Franka FR3 equipped with a Robotiq 2F-85 gripper, we collect 40K successful episodes across 18K scenes and 2.1K houses, with 407 objects from 58 categories.
Across these scenes, we vary object layouts and sample a single external camera viewpoint, subject to the target object, destination, and gripper being visible in the initial frame.

For each generated episode, we take the first RGB-D observation $(I_0,D_0)$ as the reference and follow the surface point at every valid depth pixel throughout the execution.
The resulting trajectories cover objects, the robot and gripper, and static scene geometry.
We compute these trajectories directly from simulator states and align them with robot actions in a common spatial and temporal reference.
Language descriptions, segmentation, and point visibility accompany the RGB-D observations to support task conditioning and grounding.
Figure~\ref{fig:synthetic_data} shows examples of these aligned annotations across diverse scenes.
Generation and annotation details are in~\supp{A}.
\section{Experiments}
\begin{figure*}[!t]
    \centering
    \includegraphics[width=\textwidth]{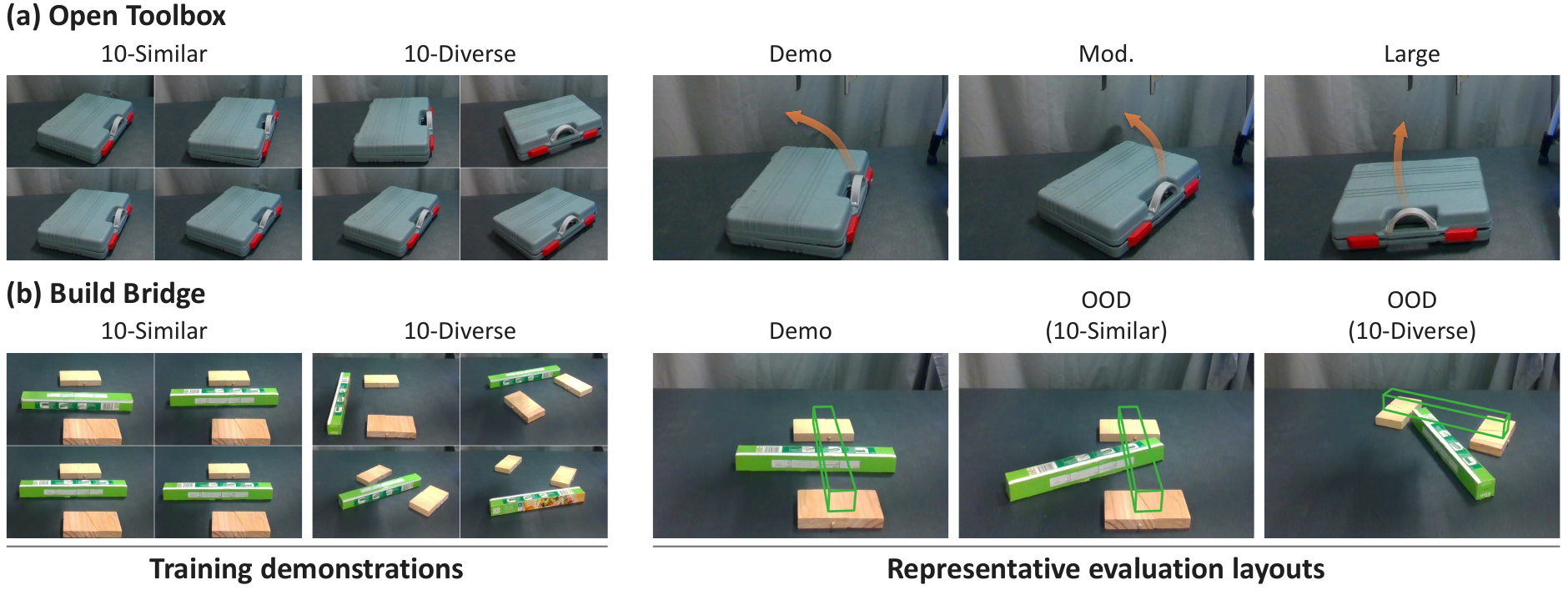}\vspace{-5pt}
    \caption{
    \textbf{Few-shot training and evaluation setups.}
    The two left columns show four representative demonstrations per training condition, 10-Similar and 10-Diverse.
    The right columns show representative evaluation layouts.
    In \textbf{(a)} Open Toolbox, orange arrows indicate the lid opening direction.
    In \textbf{(b)} Build Bridge, green boxes indicate the target bar pose, specifying both position and orientation.
}
    \label{fig:few-shot}
\end{figure*}
\newcommand{\TrialCell}[2]{\tikz[baseline=(v.base)]{
    \ifnum #1=0
        \colorlet{HeatFill}{white}
    \else
        \ifnum #1<3
            \pgfmathsetmacro{\mix}{40*(#1)}
            \colorlet{HeatFill}{HeatMid!\mix!HeatLow}
        \else
            \pgfmathsetmacro{\mix}{40*(#1)-100}
            \colorlet{HeatFill}{HeatHigh!\mix!HeatMid}
        \fi
    \fi
    \node[
        draw=white,
        line width=0.35pt,
        fill=HeatFill,
        text=HeatText,
        minimum width=\dimexpr\linewidth-0.4pt\relax,
        minimum height=1.4em,
        inner sep=0pt,
        outer sep=0pt
    ] (v) {
        \strut #1/5\ifnum #2>0\,{\scriptsize(#2P)}\fi
    };
}}

\newcommand{\TrialBest}[2]{{\bfseries\TrialCell{#1}{#2}}}

\begin{table*}[t]
\centering
\caption{
\textbf{Few-shot real-world performance.}
Both training conditions use 10 demonstrations.
Demo denotes layouts matching the demonstrations.
For Open Toolbox, Mod. and Large denote moderate and large pose shifts.
Build Bridge uses different OOD layouts for 10-Similar and 10-Diverse, with much more challenging layouts in 10-Diverse.
Entries report full successes out of five trials.
Partial success counts are shown separately in parentheses (P).
Shading reflects full success rates.
Bold indicates the highest full success count in each column, including ties.
}\vspace{-10pt}
\begingroup
\small
\setlength{\tabcolsep}{0.4pt}
\setlength{\heavyrulewidth}{0.6pt}
\setlength{\lightrulewidth}{0.35pt}
\setlength{\cmidrulewidth}{0.25pt}
\renewcommand{\arraystretch}{1.0}
\setlength{\belowrulesep}{0.6pt}
\setlength{\aboverulesep}{0.3pt}

\begin{tabularx}{\textwidth}{
    @{}
    p{.16\linewidth}
    *{3}{>{\centering\arraybackslash}X}
    @{\hspace{3pt}}
    *{3}{>{\centering\arraybackslash}X}
    @{\hspace{9pt}}
    *{2}{>{\centering\arraybackslash}X}
    @{\hspace{3pt}}
    *{2}{>{\centering\arraybackslash}X}
    @{}
}
\toprule

\multirow{3.6}{*}{Method}
& \multicolumn{6}{c}{\textbf{Open Toolbox}}
& \multicolumn{4}{c}{\textbf{Build Bridge}} \\
\cmidrule{2-7}
\cmidrule(lr){8-11}

& \multicolumn{3}{c}{10-Similar}
& \multicolumn{3}{c}{10-Diverse}
& \multicolumn{2}{c}{10-Similar}
& \multicolumn{2}{c}{10-Diverse} \\
\cmidrule(lr){2-4}
\cmidrule(lr){5-7}
\cmidrule(lr){8-9}
\cmidrule(lr){10-11}

& \textcolor{black!70}{Demo}
& \textcolor{black!70}{Mod.}
& \textcolor{black!70}{Large}
& \textcolor{black!70}{Demo}
& \textcolor{black!70}{Mod.}
& \textcolor{black!70}{Large}
& \textcolor{black!70}{Demo}
& \textcolor{black!70}{OOD}
& \textcolor{black!70}{Demo}
& \textcolor{black!70}{OOD} \\
\midrule

DP~\cite{chi2025diffusion}
& \TrialBest{5}{0}
& \TrialCell{0}{0}
& \TrialCell{0}{0}
& \TrialCell{2}{0}
& \TrialCell{0}{1}
& \TrialCell{0}{0}
& \TrialCell{3}{0}
& \TrialCell{0}{0}
& \TrialCell{0}{0}
& \TrialCell{0}{0} \\

DP3~\cite{ze20243d}
& \TrialBest{5}{0}
& \TrialCell{0}{0}
& \TrialCell{0}{0}
& \TrialBest{5}{0}
& \TrialCell{0}{0}
& \TrialCell{0}{0}
& \TrialCell{2}{0}
& \TrialCell{0}{0}
& \TrialCell{0}{0}
& \TrialCell{0}{0} \\

3PoinTr~\cite{hung20263pointr}
& \TrialBest{5}{0}
& \TrialCell{0}{0}
& \TrialCell{0}{0}
& \TrialCell{2}{0}
& \TrialCell{0}{1}
& \TrialCell{0}{0}
& \TrialCell{3}{0}
& \TrialCell{1}{0}
& \TrialCell{0}{0}
& \TrialCell{0}{0} \\

$\mu_0$~\cite{lee2026mu_0}
& \TrialBest{5}{0}
& \TrialCell{1}{1}
& \TrialCell{0}{0}
& \TrialCell{4}{1}
& \TrialCell{3}{0}
& \TrialCell{0}{0}
& \TrialBest{5}{0}
& \TrialCell{0}{0}
& \TrialCell{0}{0}
& \TrialCell{0}{0} \\

$\pi_{0.5}$~\cite{intelligence2025pi_}
& \TrialBest{5}{0}
& \TrialCell{1}{0}
& \TrialCell{0}{0}
& \TrialBest{5}{0}
& \TrialCell{2}{0}
& \TrialCell{0}{0}
& \TrialBest{5}{0}
& \TrialCell{2}{0}
& \TrialBest{5}{0}
& \TrialCell{0}{0} \\

\midrule

\textbf{TAM}
& \TrialBest{5}{0}
& \TrialBest{4}{0}
& \TrialBest{1}{2}
& \TrialBest{5}{0}
& \TrialBest{5}{0}
& \TrialBest{4}{1}
& \TrialBest{5}{0}
& \TrialBest{5}{0}
& \TrialBest{5}{0}
& \TrialBest{2}{0} \\

\bottomrule
\end{tabularx}
\endgroup
\vspace{-15pt}
\label{tab:fewshot_real}
\end{table*}

\subsection{Experimental Setup}
\label{sec:exp_setup}

We adapt TAM for manipulation using only the synthetic demonstrations described above, starting from the pretrained TrackCraft3R~\cite{nam2026trackcraft3r} checkpoint.
During this adaptation, we jointly train the action head and additional LoRA adapters with rank 128 in the video DiT, keeping the base DiT weights, pretrained TrackCraft3R LoRA weights, encoders, and track head frozen.

The resulting model is evaluated directly for zero-shot real-world manipulation and transfer in SimplerEnv, and further adapted with real demonstrations for few-shot evaluation on unseen tasks.

For real-world experiments, we use a 7-DoF Franka Emika Panda arm with a Robotiq 2F-85 two-finger gripper and a side-view RGB-D camera.
Images from a wrist-mounted camera are additionally provided to baselines that require them.
Across these settings, TAM predicts a complete action sequence from the initial RGB-D observation, instruction, and robot state, and executes it open loop.
Further implementation and robot setup details are in \supp{B} and \supp{C}.

\subsection{Zero-Shot Real-World Manipulation}
\label{sec:exp_zeroshot}

\paragrapht{Evaluation conditions.}
As we train TAM on synthetic manipulation demonstrations and evaluate whether it can interpret new real-world scenes and execute task-appropriate actions from an initial RGB-D observation.
For this evaluation, we design challenging suites beyond basic pick-and-place.
Figure~\ref{fig:zero-shot_graph}(a) illustrates the four evaluation suites:
\begin{enumerate}[label=(\roman*), leftmargin=*, nosep]
    \item Manipulating objects when both targets and destinations are partially occluded.
    \item Selecting the correct target and destination among distractors with similar colors or shapes.
    \item Manipulating thin objects whose placements require different grasp orientations.
    \item Coordinating grasping, transport, and the direction and timing of object rotation during pouring.
\end{enumerate}
    Together, these conditions test whether scene information is reflected in the interaction.
\paragrapht{Baselines and evaluation protocol.}
We compare with NovaFlow~\cite{li2026novaflow}, which combines video generation and action planning in a modular pipeline without task-specific training, and MolmoBot~\cite{deshpande2026molmob0t}, a VLM-based policy trained on 1.7 million synthetic expert trajectories.
We evaluate both baselines with their best available configurations for our test setup.
MolmoBot uses external and wrist RGB cameras with closed-loop execution, while NovaFlow and TAM use a single RGB-D view with open-loop execution.
Evaluation details and qualitative comparisons are in \supp{D}.

\paragrapht{Instruction-dependent target selection.}
Figure~\ref{fig:zero-shot_graph}(b) shows that TAM achieves the highest score in each suite, with the largest gains in grounding and occlusion.
In grounding, TAM scores 100 compared with 45 for MolmoBot.
MolmoBot performs well with unambiguous targets but repeatedly grasps the red block when instructed to select another block in distractor scenes.
TAM more consistently selects the instructed object and destination in new scenes, connecting scene understanding to appropriate grasping and placement actions.

\paragrapht{From predicted motion to complete execution.}
NovaFlow fails at multiple stages of its modular pipeline.
Hallucinations alter targets or destinations in generated videos, while occlusion and inconsistent motion can prevent reliable 3D flow extraction.
Even when grasping succeeds in pouring, immediate tilting spills almonds before the container reaches the destination, yielding at most partial success.
TAM jointly predicts scene motion and the complete action sequence from shared latents, learning transport and rotation as parts of the same interaction.

\begin{table*}[t!]
\centering
\caption{
    \textbf{Few-shot trajectory prediction errors (cm, $\downarrow$).}
    Center denotes final center position error, and bold indicates column minima.
    FDE and Center are evaluated at the last predicted step of each method against pseudo-GT at the same time.
    The shorter horizon of $\mu_0$ (70 to 85\% of the demonstration on average) leaves the demonstrated final state unevaluated.
    $^\dagger$ To enable task-specific trajectory adaptation, we additionally fine-tune the trace expert layers of $\mu_0$, beyond its standard action-expert-only fine-tuning.
}
\begingroup
\small
\setlength{\tabcolsep}{0.4pt}
\setlength{\heavyrulewidth}{0.6pt}
\setlength{\lightrulewidth}{0.35pt}
\setlength{\cmidrulewidth}{0.25pt}
\renewcommand{\arraystretch}{0.9}
\setlength{\extrarowheight}{0pt}

\begin{tabularx}{\textwidth}{
    @{}
    p{.16\linewidth}
    *{4}{>{\centering\arraybackslash}X}
    @{\hspace{9pt}}
    *{4}{>{\centering\arraybackslash}X}
    @{}
}
\toprule

\multirow{2.3}{*}{Method}
& \multicolumn{4}{c}{\textbf{Open Toolbox}}
& \multicolumn{4}{c}{\textbf{Build Bridge}} \\
\cmidrule(lr){2-5}
\cmidrule(lr){6-9}

& \textcolor{black!70}{ADE}
& \textcolor{black!70}{FDE}
& \textcolor{black!70}{DTW}
& \textcolor{black!70}{Center}
& \textcolor{black!70}{ADE}
& \textcolor{black!70}{FDE}
& \textcolor{black!70}{DTW}
& \textcolor{black!70}{Center} \\
\midrule

3PoinTr~\cite{hung20263pointr}
& 6.5 & 11.6 & 2.3 & 11.2
& 10.2 & 15.7 & 7.6 & 13.3 \\

$\mu_0^{\dagger}$~\cite{lee2026mu_0}
& 5.5 & 15.5 & 1.4 & 15.5
& \textbf{5.2} & 11.4 & \textbf{3.6} & 9.4 \\

\midrule

\textbf{TAM}
& \textbf{2.9} & \textbf{4.9} & \textbf{1.3} & \textbf{4.3}
& 5.6 & \textbf{9.9} & 4.2 & \textbf{7.4} \\

\bottomrule
\end{tabularx}

\endgroup
\vspace{-10pt}
\label{tab:track_quality}
\end{table*}

\subsection{Few-Shot Adaptation and Generalization}
\label{sec:exp_fewshot}

The zero-shot evaluations examine transfer to new environments for tasks included in manipulation pretraining.
We next evaluate whether TAM can learn a new task from limited demonstrations and adapt its execution to different scene configurations. For methods requiring track supervision, we extract pseudo 3D tracks from the demonstrations using TrackEverything~\cite{jain2026trackeverything} and retain only reliable tracks for training.
Demonstration sets, fine-tuning procedures, execution comparisons, and failure cases are detailed in \supp{E}.

\paragrapht{Tasks.}
We consider two tasks absent from manipulation pretraining, illustrated in Figure~\ref{fig:few-shot}(left).
(a) Open Toolbox involves a hinged opening motion that requires the robot to adjust both its handle grasp and opening trajectory according to the toolbox pose.
(b) Build Bridge requires placing a long bar across two blocks.
The robot must adapt its grasp to the bar pose and determine a placement position and orientation that allow the bar to rest on both blocks.
These tasks test whether the learned behavior generalizes to new scene configurations through appropriate changes in grasping and subsequent motion.

\paragrapht{Demonstrations and baselines.}
For each task, we collect two training sets containing ten demonstrations each.
The 10-Similar set uses similar initial configurations, while the 10-Diverse set varies object positions, orientations, and arrangements.
We evaluate both training conditions on Demo and OOD configurations.
We compare with the image-based policy DP~\cite{chi2025diffusion} and the depth-based policy DP3~\cite{ze20243d}.
We also include 3PoinTr~\cite{hung20263pointr} and $\mu_0$~\cite{lee2026mu_0}, which use 3D point tracks, and $\pi_{0.5}$~\cite{intelligence2025pi_}, a pretrained vision-language-action model designed for generalizable manipulation.

\paragrapht{Adapting a hinged interaction.}
For Open Toolbox, we evaluate Demo, Mod., and Large configurations.
Mod. requires adjustments to the handle grasp, while Large also requires substantial changes to the opening trajectory.
As shown in Table~\ref{tab:fewshot_real}, all methods achieve full scores on Demo after training on 10-Similar.
However, their performance differs when the toolbox pose changes.
The strongest baseline performance on Mod. comes from $\mu_0$ and $\pi_{0.5}$, but all baselines score zero on Large.
Training on 10-Diverse improves performance on Mod. for some methods, but all baselines still fail on Large.
DP and 3PoinTr even perform worse on Demo with 10-Diverse, indicating difficulty learning the task from the more varied demonstrations.
TAM adapts both its grasp and opening trajectory to the changed toolbox pose, achieving full success in 4/5 trials on Large with 10-Diverse, with one partial success.
Even with 10-Similar, it achieves one full success and two partial successes in five trials.

\paragrapht{Adapting object-to-object placement.}
Build Bridge additionally requires relating the manipulated object to a destination defined by two separate blocks.
With 10-Similar, TAM achieves full success in 5/5 trials on both Demo and OOD, while baseline performance decreases substantially when the bar placement changes.
For 10-Diverse, several baselines struggle even on Demo.
In the more challenging OOD configurations used for 10-Diverse, TAM succeeds in 2/5 trials while all baselines fail.
TAM adjusts both the predicted motion and robot actions to the changed layout in successful executions, supporting spatial generalization of the newly learned task.

\subsection{Motion Forecasting on New Tasks}
\label{sec:exp_forecasting}

\begin{figure}[t]
    \centering
    \includegraphics[width=\linewidth]{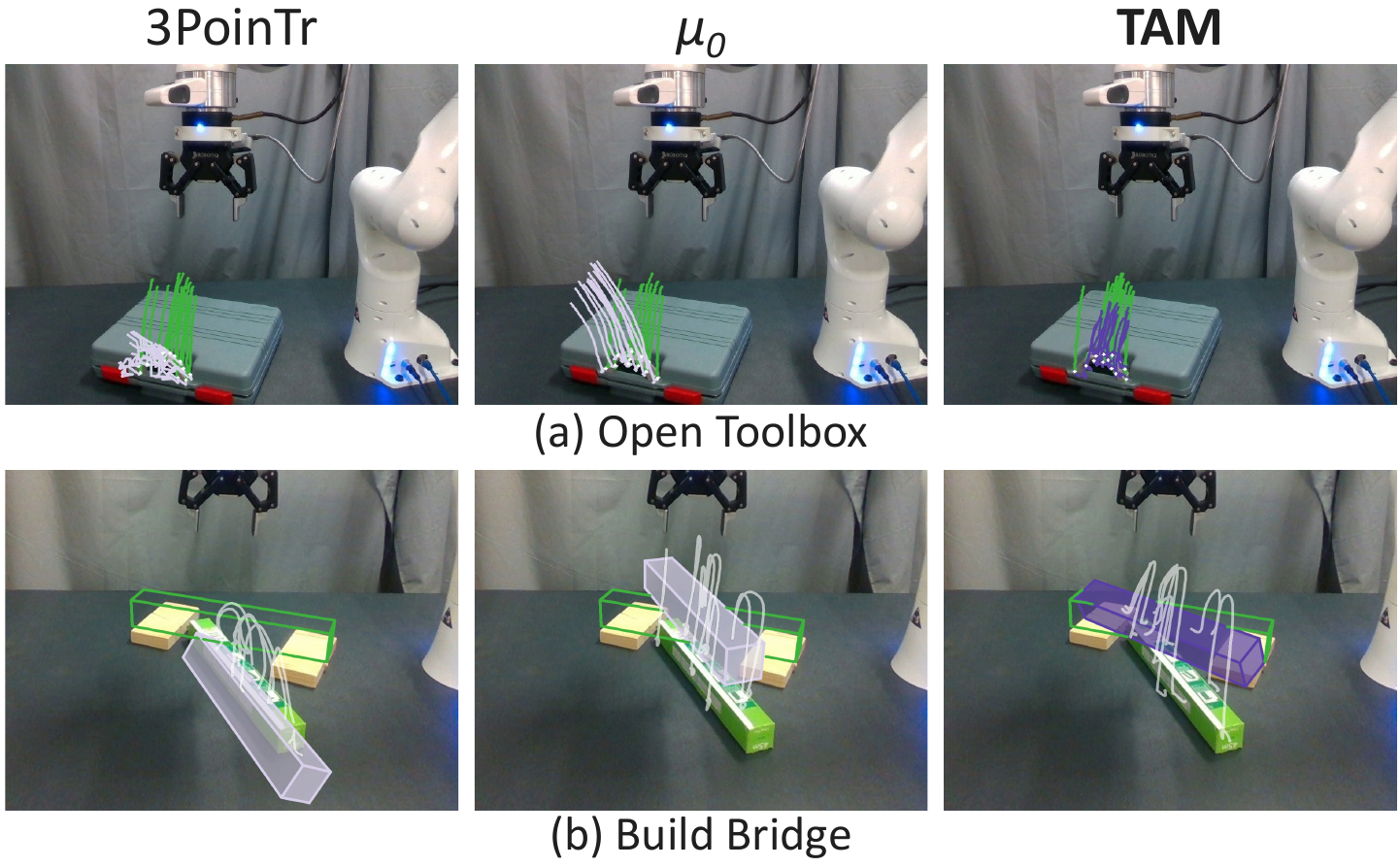}\vspace{-5pt}
    \caption{
        \textbf{Few-shot trajectory visualization.}
        Reference (pseudo-GT) trajectories and positions are shown in green.
        In \textbf{(b)}, we additionally visualize the final object pose for Build Bridge, obtained by Kabsch alignment between uniformly sampled initial object points and their predicted final positions.
        }\vspace{-20pt}
    \label{fig:3D_track}
\end{figure}

\paragrapht{Evaluation protocol and baselines.}
We assess spatial generalization of predicted trajectories on the same two tasks using models trained with 10-Diverse and ten OOD demonstrations excluded from training.
As in few-shot training, we extract reliable 3D tracks and use them as pseudo ground truth.
We report average displacement error (ADE), final displacement error (FDE), dynamic time warping (DTW), and final object center error.
ADE and DTW measure trajectory agreement, while FDE and center error measure the accuracy of the predicted terminal positions at the point and object levels, respectively. Metric details are in \supp{F}.

We compare with 3PoinTr and $\mu_0$, which also use 3D motion representations for action generation.
For $\mu_0$, we additionally train the Trace Expert Layers for track prediction.

\paragrapht{Forecasting the interaction outcome.}
As shown in Table~\ref{tab:track_quality}, TAM achieves the lowest FDE and final object center error on both tasks, indicating more accurate forecasts of final object positions across different scene configurations.
In the examples visualized in Figure~\ref{fig:3D_track}, the trajectories predicted by TAM align most closely with the reference trajectories.
Together with the execution results, these findings support spatial generalization in both predicted scene motion and robot actions.

\subsection{Ablation of Joint Learning}
\label{sec:exp_joint}
\begin{table}[t]
\centering
\caption{
\textbf{Training-strategy ablation.}
    Each strategy is evaluated over 20 trials, with five trials per setting. Setting labels indicate block color $\to$ destination bowl color.
}\vspace{-10pt}
\small
\setlength{\tabcolsep}{3pt}
\setlength{\aboverulesep}{1pt}
\setlength{\belowrulesep}{1pt}
\renewcommand{\arraystretch}{1.12}

\begin{tabular*}{\columnwidth}{
    @{\extracolsep{\fill}}lccc@{}
}
\toprule
Setting & Action-only & 2-stage & \textbf{Joint (TAM)} \\
\midrule

Red $\to$ Blue
& 3/5 & \textbf{5/5} & \textbf{5/5} \\

Red $\to$ Red
& 0/5 & \textbf{5/5} & \textbf{5/5} \\

White $\to$ Blue
& 1/5 & 1/5 & \textbf{4/5} \\

Blue $\to$ Blue
& 1/5 & 0/5 & \textbf{5/5} \\

\midrule

Overall
& 5/20 (25\%) & 11/20 (55\%) & \textbf{19/20 (95\%)} \\

\bottomrule
\end{tabular*}
\vspace{-5pt}

\label{tab:ablation}
\end{table}
\begin{figure}[t!]
    \centering
    \includegraphics[width=\linewidth]{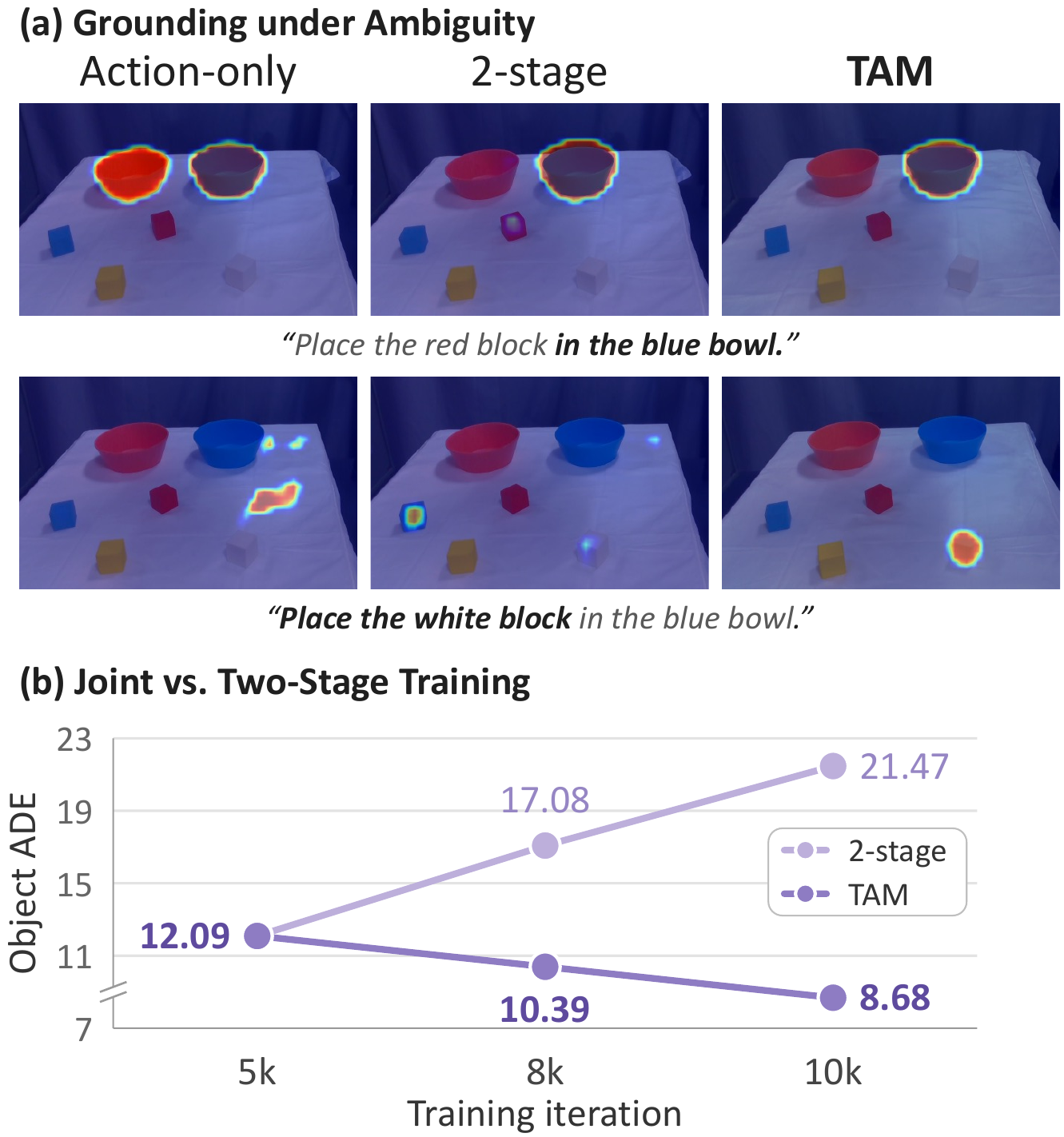}\vspace{-10pt}
\caption{
    \textbf{Joint training ablation.}
    \textbf{(a)} Action-only confuses red and blue bowls (top), and both Action-only and 2-stage fail to localize the white block (bottom).
    \textbf{(b)} Object ADE ($\downarrow$) on 400 held-out synthetic samples, comparing action loss alone (2-stage) with joint losses (\textbf{TAM}) from a shared 5k checkpoint.
}\vspace{-15pt}
    \label{fig:ablation}
\end{figure}

\paragrapht{Training strategies.}
To evaluate joint track and action supervision of the shared 3D tracker latents, we compare three training strategies using the same architecture and synthetic demonstration dataset.
Action-only trains with the action objective without dense track supervision.
The 2-stage variant first learns motion forecasting and then updates the shared representation using only the action objective.
Joint keeps both objectives active during action learning.
We evaluate these variants on the zero-shot grounding conditions illustrated in Figure~\ref{fig:zero-shot_graph}(a)(ii). Training schedules and additional ablations on the action head design are in \supp{G} and \supp{I}, respectively.

\paragrapht{Grounding and execution.}
Table~\ref{tab:ablation} reports success rates of 25\%, 55\%, and 95\% for Action-only, 2-stage, and Joint, respectively.
Action-only frequently fails to distinguish the instructed destination.
In Figure~\ref{fig:ablation}(a), its destination mask activates both bowls despite the instruction specifying one color.
The 2-stage variant improves destination selection in these simpler conditions, but remains vulnerable to distractors and low-contrast targets.
Figure~\ref{fig:ablation}(b) further shows that forecasting accuracy decreases during the action-only stage of 2-stage training, while it improves under Joint.
These results support retaining track supervision during action learning to preserve forecasting accuracy and improve execution beyond motion pretraining alone.

\subsection{Zero-Shot Transfer on SimplerEnv}
\label{sec:exp_simpler}

\begin{table}[t]
\centering
\caption{
\textbf{Zero-shot evaluation on SimplerEnv WidowX.}
Success rates (\%) per task, with average success and grasp rates.
No method is fine-tuned on benchmark data.
Bold, underlined, and italicized values indicate the best,
second-best, and third-best results, respectively.
}\vspace{-5pt}
\small
\setlength{\tabcolsep}{3pt}
\renewcommand{\arraystretch}{1.12}

\resizebox{\columnwidth}{!}{
\begin{tabular}{lc cccc cc}
\toprule
Method & Input & Spoon & Carrot & Stack & Eggplant & Succ. & Grasp \\
\midrule

\multicolumn{8}{l}{
\textit{Trained on in-domain real data (OXE~\cite{o2024open} incl.\ Bridge)}
} \\

RT-1-X~\cite{brohan2022rt}
& RGB & 0.0 & 4.2 & 0.0 & 0.0 & 1.1 & 11.5 \\

OpenVLA~\cite{kim2024openvla}
& RGB & 0.0 & 0.0 & 0.0 & 4.1 & 1.0 & 14.6 \\

Octo-Base~\cite{team2024octo}
& RGB & 12.5 & 8.3 & 0.0 & \textit{43.1} & 16.0 & 46.5 \\

Octo-Small~\cite{team2024octo}
& RGB & \underline{47.2} & 9.7 & 4.2
& \underline{56.9} & 30.0 & \textit{58.4} \\

RoboVLM~\cite{li2024towards}
& RGB & 20.8 & \textit{25.0} & \textit{8.3}
& 0.0 & 13.5 & 19.8 \\

SpatialVLA~\cite{qu2025spatialvla}
& RGB & 20.8 & 20.8 & \underline{25.0}
& \textbf{70.8} & \underline{34.4} & 51.1 \\

\midrule
\multicolumn{8}{l}{\textit{Pretrained modular pipeline}} \\

SoFar~\cite{qi2026sofar}
& RGB-D & \textbf{58.3} & \underline{66.7} & \textbf{70.8}
& 37.5 & \textbf{58.3} & \textbf{74.0} \\

\midrule
\multicolumn{8}{l}{
\textit{Trained on out-of-domain synthetic data (FR3)}
} \\

MolmoBot-Img$^\dagger$~\cite{deshpande2026molmob0t}
& RGB & 0.0 & 45.8 & 0.0 & 0.0 & 11.5 & -- \\

\textbf{TAM}
& RGB-D & \textit{29.2} & \textbf{79.2} & 4.2
& 16.7 & \textit{32.3} & \underline{72.9} \\

\bottomrule
\end{tabular}
}

\vspace{3pt}
\parbox{\columnwidth}{\footnotesize
$^\dagger$Evaluated on SIMPLER-DROID with its training robot (FR3)
and excluded from ranking.
}
\vspace{-15pt}

\label{tab:simpler_zeroshot}
\end{table}
After manipulation training exclusively on synthetic demonstrations from a Franka FR3 with a Robotiq gripper, TAM transfers zero-shot to the WidowX in SimplerEnv~\cite{li2024evaluating}.
Training does not include manipulating carrots or eggplants, placing objects in baskets or on towels, or stacking.
Table~\ref{tab:simpler_zeroshot} reports an average task success rate of 32.3\%, competitive with the compared policies trained on Bridge data.
TAM achieves an average grasp rate of 72.9\%, the highest among the compared learned policies, and a task success rate of 79.2\% on Carrot$\rightarrow$Plate.
Evaluation details are provided in \supp{H}.
\section{Conclusion}
\label{sec:conclusion}
We presented Track Action Model (TAM), which repurposes a pretrained 3D tracker for joint motion forecasting and robot action prediction.
Its action head connects shared motion latents to initial scene geometry and robot state through reference correspondence.
Experiments demonstrate zero-shot synthetic-to-real transfer and spatial generalization of both forecasts and actions on new tasks learned from ten real-world demonstrations.
Ablations support retaining track supervision to preserve forecasting accuracy and improve execution.

\paragrapht{Limitations.}
TAM requires RGB-D input to ground predictions in 3D geometry and currently executes open-loop, leaving closed-loop replanning for future work.

\section{Acknowledgments}
The authors acknowledge the computational resources provided by the Isambard-AI National AI Research Resource (AIRR), operated by the University of Bristol and funded by the UK Government through UK Research and Innovation (UKRI) and the Science and Technology Facilities Council (STFC) [ST/AIRR/I-A-I/1023]. We also acknowledge the EuroHPC Joint Undertaking (EuroHPC JU) for awarding access to the JUPITER supercomputer (Project ID: EHPC-DEV-2026D09-037), hosted by the Jülich Supercomputing Centre (JSC), Germany.

{
    \small
    \putbib
}

\end{bibunit}


\clearpage

\begin{bibunit}

\clearpage
\onecolumn
\setcounter{page}{1}

\begingroup
\renewcommand{\twocolumn}[1][]{#1}
\maketitlesupplementary
\par
\endgroup

\setcounter{section}{0}
\renewcommand{\thesection}{\Alph{section}}

\begingroup
\linespread{1.12}\selectfont
\setlength{\parskip}{5pt}

\section*{Overview}

This supplementary material provides details of synthetic data generation,
model implementation, and experimental protocols, together with additional
benchmark results, ablations, and qualitative analyses.

The document is organized as follows:
\begin{itemize}
    \setlength{\itemsep}{6pt}
    \setlength{\parsep}{0pt}

    \item \textbf{Section~\ref{supp:data_generation}:}
    Synthetic data generation and aligned track--action annotations.

    \item \textbf{Section~\ref{supp:implementation}:}
    Model implementation, training objectives, and optimization.

    \item \textbf{Section~\ref{supp:robot_setup}:}
    Robot hardware, camera configurations, and wrist-view alignment.

    \item \textbf{Section~\ref{supp:zeroshot}:}
    Zero-shot evaluation protocols, baseline configurations,
    and failure analysis.

    \item \textbf{Section~\ref{supp:fewshot}:}
    Few-shot demonstration sets, adaptation procedures,
    and success criteria.

    \item \textbf{Section~\ref{supp:forecasting}:}
    Motion forecasting evaluation, pseudo ground truth,
    trajectory metrics, and comparisons over matched prediction intervals.

    \item \textbf{Section~\ref{supp:joint_ablation}:}
    Training-strategy ablations and forecasting accuracy
    during action learning.

    \item \textbf{Section~\ref{supp:simpler}:}
    Cross-embodiment evaluation on SimplerEnv.

    \item \textbf{Section~\ref{supp:head_ablation}:}
    Action-head ablations and task-dependent geometric cues.

    \item \textbf{Section~\ref{supp:libero}:}
    LIBERO-Spatial and LIBERO-PRO evaluation,
    including inference protocols and timing.

    \item \textbf{Section~\ref{supp:qualitative}:}
    Additional 2D and 3D visualizations of predicted scene tracks
    and TCP plans.

\end{itemize}
\par
\endgroup

\twocolumn
\begin{figure*}[!t]
    \centering
    \includegraphics[width=\textwidth]{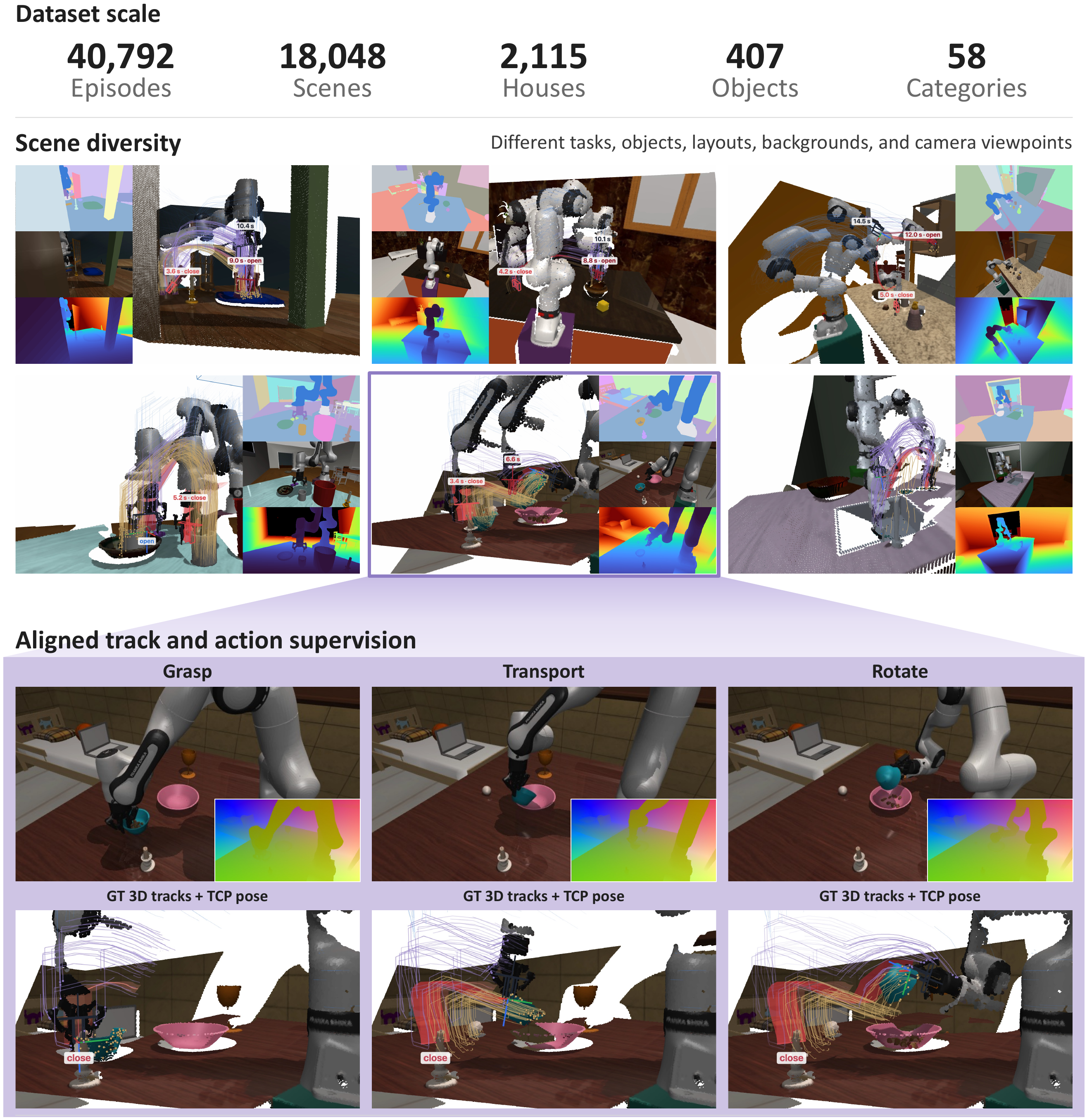}
    \caption{
        \textbf{Synthetic manipulation data and aligned supervision.}
        (top) Dataset scale.
        (middle) Six example scenes illustrating diversity in environments, objects, and layouts across pick-and-place and pouring episodes.
        (bottom) RGB observations, dense 3D tracks, and TCP poses at matched timestamps from a pouring episode.
        Track annotations cover the manipulated object, destination, gripper, and background.
        The tracks and robot actions are obtained from the same simulated execution and aligned in time and in a shared camera coordinate frame.
    }
    \label{fig:sup_synthetic_data}
\end{figure*}
\clearpage

\section{Synthetic Data Generation}
\label{supp:data_generation}

\paragrapht{Generation pipeline.}
We generate synthetic manipulation demonstrations in MuJoCo~\cite{todorov2012mujoco} using MolmoSpaces~\cite{kim2026molmospaces} assets.
A Franka FR3 equipped with a Robotiq 2F-85 gripper executes IK-based scripted demonstrations under varied object layouts and camera viewpoints.
We retain successful episodes based on checks of the simulated task outcome.
RGB images, depth maps, and segmentation maps are generated with the built-in MuJoCo OpenGL renderer using headless EGL.
Dense trajectories are computed from the corresponding simulation states and aligned with the recorded robot actions.
Table~\ref{tab:supp_synth_data} summarizes the dataset.
Figure~\ref{fig:sup_synthetic_data} shows the dataset scale, representative scenes, and aligned dense tracks and robot actions from a pouring episode.

\begin{table}[t]
\centering
\caption{Synthetic manipulation dataset statistics.}
\label{tab:supp_synth_data}
\small
\begin{tabular}{@{}lr@{}}
\toprule
Statistic & Count \\
\midrule
Successful episodes & 40,792 \\
Scenes & 18,048 \\
Houses & 2,115 \\
Objects & 407 \\
Object categories & 58 \\
\bottomrule
\end{tabular}
\end{table}

\paragrapht{Dense point correspondence.}
For every pixel with valid depth in frame 0, we record its associated simulation body and its position in that body's local coordinate frame.
This includes points on the robot and scene objects.
The position of a reference point at time $t$ is obtained from the body transform:
\begin{equation}
    \mathbf{p}(t)
    =
    R_{\mathrm{body}}(t)\mathbf{p}_{\mathrm{local}}
    +
    \mathbf{t}_{\mathrm{body}}(t),
    \label{eq:supp_track_annotation}
\end{equation}
where $\mathbf{p}_{\mathrm{local}}$ is the stored local position.
The body rotation and translation are expressed in the initial camera frame.
This construction preserves the identity of each reference point throughout the episode, including when it becomes occluded.

\paragrapht{Visibility annotation.}
A reference point is labeled visible when its projection lies inside the image, its depth agrees with the rendered depth, and the segmentation at the projected location matches its associated body.
The depth difference must be smaller than
$\max(0.005\,\mathrm{m},0.01z)$,
where $z$ is the point depth in camera coordinates.
The segmentation check allows a one-pixel tolerance.

\paragrapht{Language and grounding annotations.}
For pick-and-place, we construct instructions from fixed templates containing the target object, placement relation, and destination.
Object and destination names are taken from asset metadata or manually assigned for primitive objects and fixtures.
The data loader prepends ``The robot should'' before text encoding.

Grounding supervision is derived from the initial-frame segmentation, which stores a MuJoCo body ID at each pixel.
The object and destination masks group the corresponding bodies with their descendants under the same root.
For shelf and cubby placements, the destination mask covers the placement surface.
The gripper mask includes the gripper base and finger links, excluding the robot arm.

\paragrapht{Temporal sampling and alignment.}
Episodes are recorded at 15 frames per second.
Training uses $K+1=22$ prediction slots, comprising the initial observation and 21 future slots spanning the interaction.
These slots correspond to the frames indexed by $k$ in the main paper and do not represent consecutive video frames.
For episodes containing grasp and release events, the events are assigned to slots 8 and 17, respectively, using zero-based indexing.
We sample uniformly within the intervals between event boundaries, so the complete sequence need not have uniform temporal spacing.
Tracks and robot actions use the same sampled timestamps and are expressed in the initial camera frame.

\section{Implementation Details}
\label{supp:implementation}

\paragrapht{Initialization and trainable parameters.}
We initialize TAM from the official TrackCraft3R~\cite{nam2026trackcraft3r} checkpoint.
The pretrained backbone and its rank-1024 tracker LoRA~\cite{hu2021lora} remain frozen, with the tracker LoRA kept active.
We add trainable rank-128 LoRA parameters to the attention query, key, value, and output projections and to the two feed-forward projections.
This adapts 300 linear layers across 30 transformer blocks.
The DiT and task heads contain 2.99B parameters in total, of which 175.4M are trainable.
All three VAEs, the umT5 text encoder, and the pretrained track head remain frozen.
The input resolution is $480\times832$, corresponding to a latent resolution of $60\times104$.

\paragrapht{Forecasting inputs.}
The backbone receives the encoded initial RGB-D observation, learnable future latents, and language conditioning.
TAM directly regresses the forecast representation from these inputs in a single forward pass.

\paragrapht{Reference-aligned point tokens.}
We select up to 256 points from each of the object, destination, and gripper groups.
For each selected point and prediction slot, the tokenizer concatenates a 32-dimensional track and visibility latent, a 16-dimensional initial pointmap latent, two 3-dimensional offsets, and a 3-dimensional upward direction.
The offsets describe the point relative to the initial TCP position and its group center.
The upward direction is expressed in the initial camera frame.
An MLP projects the resulting 57-dimensional input to a 256-dimensional point token, and a learned group embedding distinguishes object, destination, and gripper points.

\paragrapht{Action queries and decoder.}
We use one learned action query for each of the 22 prediction slots.
Each query is conditioned on the initial TCP position, its 6-dimensional rotation representation, the upward direction in camera coordinates, and the initial gripper state.
The gripper state contains the joint position indicating gripper opening and the binary open/close command applied at the initial observation.
Each query also receives a shape cue summarizing the initial object's orientation and extent.
Language cross-attention incorporates instruction embeddings from the frozen umT5 encoder.
The language conditioning branch uses zero initialization.

The decoder contains two blocks with hidden dimension 256 and four attention heads.
Each block applies point cross-attention, temporal self-attention, and a feed-forward network.
The position head combines an attention-weighted average of initial point coordinates with a predicted offset.
The rotation head predicts a 6-dimensional relative rotation, which is composed with the initial TCP orientation.
The gripper head produces a closure logit.

\paragrapht{Joint training objective.}
The joint objective is
\begin{equation}
    \begin{aligned}
        L ={}&
        300L_{\mathrm{track}}^{\mathrm{focus}}
        + L_{\mathrm{vis}}
        + 0.5L_{\mathrm{mask}}\\
        &+ 0.1L_{\mathrm{attn}}
        + 0.1L_{\mathrm{action}}.
    \end{aligned}
    \label{eq:supp_joint_loss}
\end{equation}
Here, $L_{\mathrm{track}}^{\mathrm{focus}}$ supervises dense point motion with additional temporal weighting around grasp and release.
Visibility is supervised with binary cross-entropy.
$L_{\mathrm{mask}}$ and $L_{\mathrm{attn}}$ supervise the task masks and language grounding through attention, respectively.
The main paper groups the track and visibility terms under $L_{\mathrm{trk}}$, and the mask and attention terms under $L_{\mathrm{ground}}$.
The equation above specifies the individual loss weights.

The action objective is a weighted average over prediction slots:
\begin{equation}
    L_{\mathrm{action}}
    =
    \frac{
        \sum_{k=0}^{K} w_k
        \left(
            L_{\mathrm{pos},k}
            + L_{\mathrm{rot},k}
            + 0.5L_{\mathrm{grip},k}
        \right)
    }{
        \sum_{k=0}^{K} w_k
    }.
    \label{eq:supp_action_loss}
\end{equation}
$L_{\mathrm{pos},k}$ applies Smooth-L1 loss with $\beta=2$ to the Euclidean distance between the predicted and ground-truth TCP positions, expressed in centimeters.
The rotation loss is $L_{\mathrm{rot},k}=10\theta_k^2$, where $\theta_k$ is the geodesic rotation error in radians.
When gripper symmetry is enabled, we use the smaller error obtained from the original target orientation and its $180^\circ$ rotation about the gripper approach axis.
$L_{\mathrm{grip},k}$ uses binary cross-entropy with logits against the binary open/close command.
For clips containing grasp and release events at slots $g$ and $r$, the slot weights are
\begin{equation}
\begin{aligned}
w_0 &= 0,\\
w_k &= 0.3
      + \exp\!\left(-\frac{(k-g)^2}{18}\right)\\
    &\quad + \exp\!\left(-\frac{(k-r)^2}{18}\right),
      \quad 1 \leq k \leq K.
\end{aligned}
\end{equation}
These weights emphasize actions near grasp and release while retaining supervision throughout the interaction.
They are separate from the temporal weighting of the track objective.

\paragrapht{Training schedule and head fitting.}
We first train motion forecasting for 5,000 steps.
We then cache the resulting latents and fit the action head for 20 epochs with the backbone fixed.
Joint training subsequently updates the shared representation and task heads for another 10,000 steps, giving a 15,000-step backbone training schedule.
The intermediate head-fitting epochs are separate from this step count.

During frozen-backbone head fitting, we use
\begin{equation}
    L_{\mathrm{head}}
    =
    L_{\mathrm{action}}
    + 3L_{\mathrm{preserve}},
    \label{eq:supp_head_loss}
\end{equation}
where $L_{\mathrm{preserve}}$ regularizes the head against changes from fixed reference action predictions.
This term applies to head fitting and is not part of the joint backbone objective in Eq.~\ref{eq:supp_joint_loss}.

\paragrapht{Optimization.}
We use AdamW with zero weight decay.
The learning rates are $10^{-5}$ for the new backbone LoRA parameters and $10^{-4}$ for the task heads.
Backbone training uses eight GH200 GPUs across two nodes, with four GPUs per node.
The global batch size is eight clips, with one gradient accumulation step.
We use the final checkpoint of each prescribed training schedule.

\section{Robot Setup}
\label{supp:robot_setup}
\begin{figure}[!t]
    \centering
    \includegraphics[width=\columnwidth]{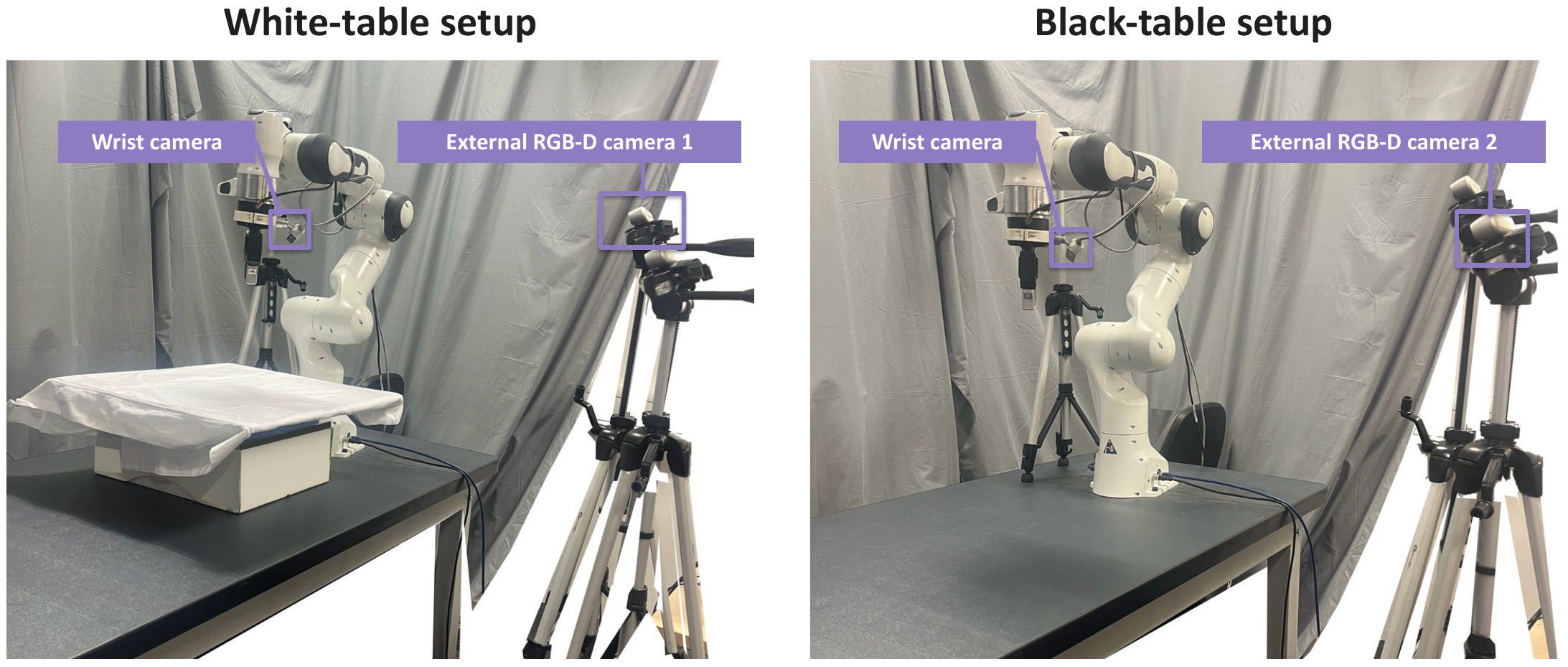}
    \caption{
        \textbf{Real-world robot setup.}
        (left) The white-table setup for zero-shot evaluation.
        (right) The black-table setup for few-shot experiments.
        External RGB-D cameras 1 and 2 provide observations for the respective settings.
        The wrist camera is used only by methods that take wrist observations, while TAM uses a single external RGB-D view.
    }
    \label{fig:sup_robot_setup}
\end{figure}
\begin{figure}[!t]
    \centering
    \includegraphics[width=\columnwidth]{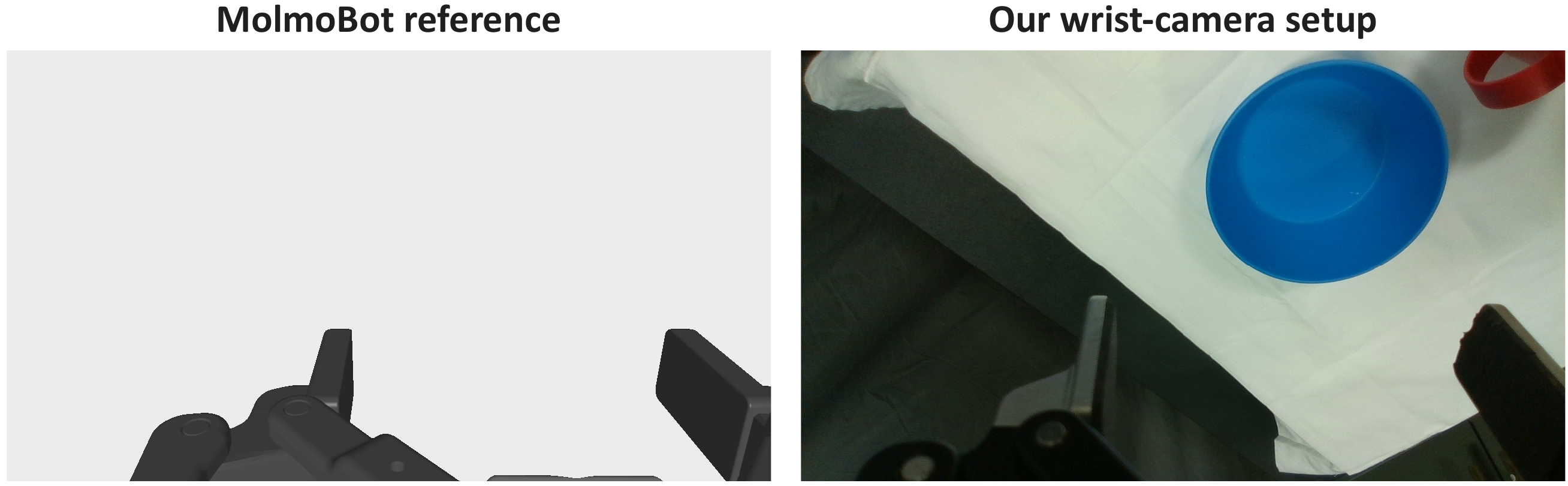}
    \caption{
        \textbf{Wrist-camera view.}
        (left) The reference view reproduced from MolmoBot~\cite{deshpande2026molmob0t}.
        (right) Our wrist-camera view, positioned to show both gripper fingers and the space between them, with framing matched as closely as possible to the reference.
    }\vspace{-10pt}
    \label{fig:sup_wrist}
\end{figure}

\paragrapht{Hardware.}
Real-world experiments use a Franka Emika Panda robotic arm, while synthetic demonstrations use a Franka FR3.
Both robots are equipped with a Robotiq 2F-85 gripper.
Intel RealSense D435i cameras provide the external RGB-D observations and wrist view.
External camera 1 is used for zero-shot experiments, while external camera 2 is used for few-shot experiments.
The same wrist-camera setup is used in both settings.
Figure~\ref{fig:sup_robot_setup} shows the zero-shot (left) and few-shot (right) setups, with the external RGB-D and wrist cameras labeled.

\paragrapht{Camera inputs.}
We position the wrist camera to show both gripper fingers and the space between them, with framing as close as possible to MolmoBot's reference view~\cite{deshpande2026molmob0t}.
Figure~\ref{fig:sup_wrist} compares the reference view (left) with our wrist-camera view (right).
We use this wrist-camera configuration for all experiments and demonstration collection involving wrist observations.
Wrist RGB observations are provided only to models that use wrist-camera inputs.
TAM uses a single initial RGB-D observation from the corresponding external camera and does not use the wrist view.

\paragrapht{Camera calibration.}
For the few-shot setups, we estimate the camera-to-base transform from 21 poses of a flange-mounted ArUco marker using the Daniilidis hand-eye calibration method.
The median reprojection errors are 1.2 pixels for Build Bridge and 0.77 pixels for Open Toolbox.

\paragrapht{Plan preparation.}
Predicted TCP poses are transformed from camera coordinates into the robot base frame.
For the few-shot executions, we interpolate positions linearly and rotations using spherical linear interpolation, producing 99 target poses at intervals of 0.192\,s.
Joint configurations along the interpolated trajectory are computed using damped least-squares inverse kinematics with damping coefficient $10^{-3}$.
TAM executes the resulting plan open-loop without visual replanning.

\section{Zero-Shot Real-World Evaluation}
\label{supp:zeroshot}

\paragrapht{Evaluation conditions.}
We evaluate task types included in synthetic manipulation training under new real-world visual and spatial conditions.
The evaluation covers four conditions.
\begin{enumerate}
    \item Manipulation with partially occluded targets and destinations.
    \item Instruction-dependent target and destination selection among distractors.
    \item Thin-object manipulation requiring changes in grasp orientation.
    \item Pouring, including grasping, transport, and object rotation.
\end{enumerate}
We conduct ten trials per method in each evaluated suite.
Initial configurations vary across the ten trials within each suite.
All evaluated methods use the same initial configuration for each corresponding trial.
MolmoBot is not evaluated on pouring because this task is absent from its released Franka training data.

\paragrapht{Scoring and partial outcomes.}
We assign scores of 1, 0.5, and 0 to success, partial success, and failure, respectively, and report the mean episode score multiplied by 100.
A successful pick-and-place execution moves the instructed object to the instructed destination without substantially disrupting the surrounding scene.
Partial credit is assigned when an execution manipulates the instructed target but does not complete the task cleanly because of substantial scene disruption.
Examples include lifting the tablecloth together with the target or destabilizing occluding cups through contact.
This criterion applies to the grounding, occlusion, and thin-object suites.

For example, MolmoBot's partial-credit grounding trial involved repeated unsuccessful grasp attempts that displaced the tablecloth.
It subsequently lifted the instructed block together with the cloth without completing the required pick-and-place.
NovaFlow's partial-credit thin-object trial similarly grasped the tablecloth together with the target.
For pouring, success requires pouring almonds into the target plate without spillage, while executions that spill almonds outside the plate receive partial credit.

The zero-shot grounding suite and the training-strategy ablation use separate trial sets.
The latter reports binary success rather than partial-credit scores.
\begin{figure*}[!t]
    \centering
    \includegraphics[width=\textwidth]{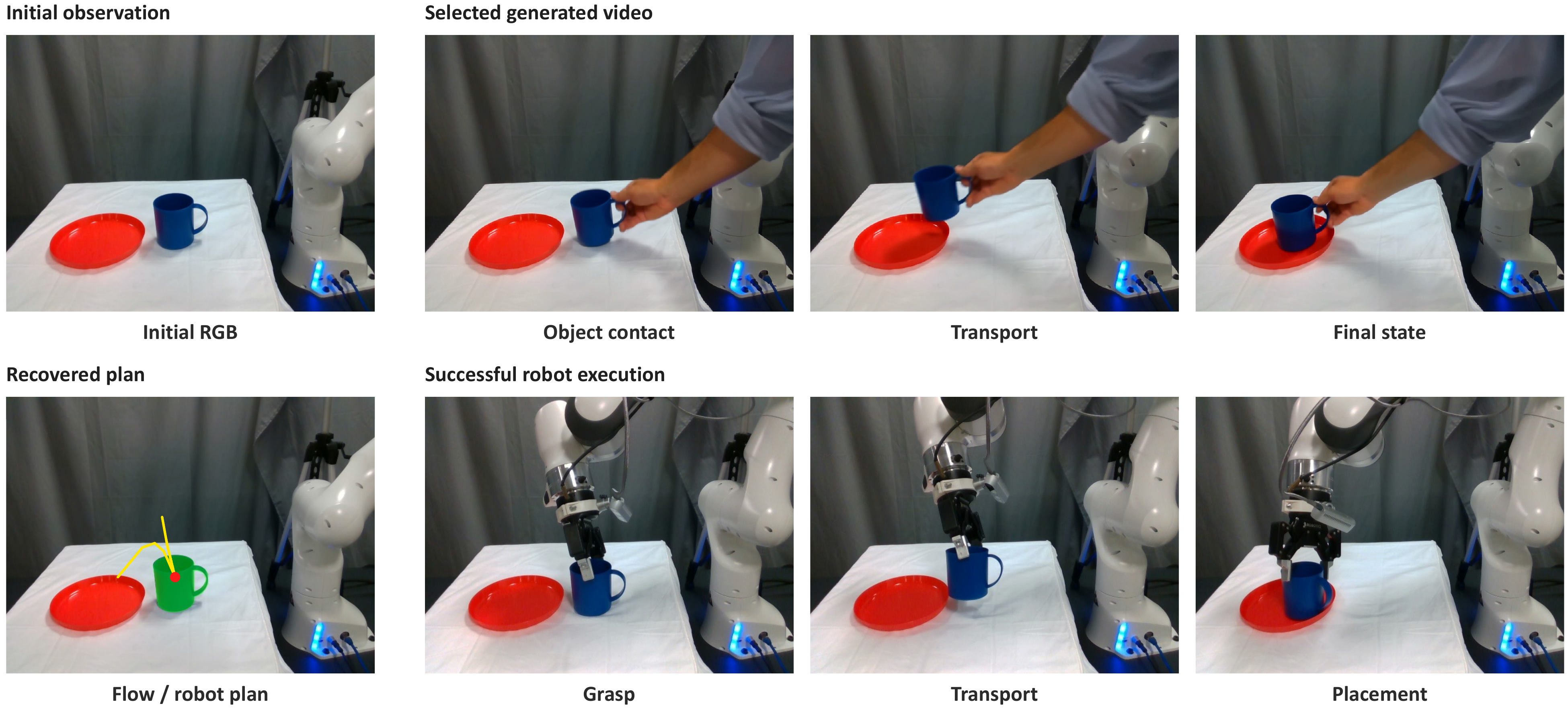}
    \caption{
        \textbf{NovaFlow in an uncluttered scene.}
        The task is to place a blue cup on a red plate.
        The same initial RGB observation and instruction are used to generate four video candidates with different seeds.
        Two to three candidates show plausible contact, transport, and final placement.
        These candidates are processed through 3D flow extraction and planning, with occluded tracks included, and one resulting plan is selected for execution.
        We show the initial observation, selected generated-video frames, recovered flow and robot plan, and successful execution.
        Across five trials, plans are obtained in all five and execution succeeds in four.
    }\vspace{-5pt}
    \label{fig:sup_novaflow_clean}
\end{figure*}

\paragrapht{Baseline configurations.}
We use the released NovaFlow~\cite{li2026novaflow} and MolmoBot~\cite{deshpande2026molmob0t} models.
We configure their inputs and execution procedures for our setup and provide the candidate-selection and execution support described below.

\paragrapht{NovaFlow.}
We follow NovaFlow's pipeline and released settings as closely as possible for our robot setup, using off-the-shelf models for prompt expansion, video generation, tracking, segmentation, and grasp generation.
We capture a $640\times480$ external RGB-D observation with the arm moved away from the workspace.
Following NovaFlow, we write the prompt in Chinese and specify manipulation by a visible human hand, a stationary camera, and an unobstructed view of the target object.
Gemini 3.1 Pro Preview~\cite{team2023gemini} expands the prompt with scene details, and we use its first response without manual revision.
Wan2.1-I2V-14B-720P~\cite{wan2025wan} generates four video candidates with seeds 42 to 45, each containing 41 frames at $1280\times720$ resolution.
Generation uses 40 sampling steps, guidance scale 5.0, and shift 5.
We replace FlashAttention with PyTorch scaled dot-product attention on our ARM-based system.

For each trial, we manually select the candidate that best follows the instruction and preserves the observed scene.
We extract 3D point trajectories using TAPIP3D~\cite{zhang2026tapip3d}, with MegaSaM~\cite{li2025megasam} and Depth Anything ViT-L~\cite{yang2024depth} providing depth estimation.
GroundingDINO~\cite{liu2024grounding} and SAM2.1 Hiera-Large~\cite{ravi2025sam} identify the instructed object in the initial frame using a short English description.
Tracks originating inside this mask provide the object flow.
We first retain only tracks visible throughout the generated video and retry with occluded tracks enabled when too few tracks remain for planning.
GraspGen~\cite{murali2026graspgen} generates grasp candidates from the object point cloud.
We filter these candidates for scene collisions, grasp orientation, and table clearance, then propagate the selected grasp using rigid object motion estimated from the tracks to construct the robot trajectory.
Plans use 12 slots spaced 1.5\,s apart and are executed open-loop.

In addition to manual video selection and occluded-track retries, the uncluttered-scene evaluation below allows planning from multiple plausible video candidates.
These adjustments give the baseline additional opportunities to obtain an executable plan.

\paragrapht{MolmoBot.}
MolmoBot retains external and wrist RGB observations with closed-loop execution.
We retain its released model inference settings.
We reduce execution speed and limit joint velocity to mitigate abrupt motions.
We allow additional attempts after interruptions triggered by the fingertip-height limit or a controller reflex.
These recovery attempts remain part of the same trial.
This additional retry support is provided only to MolmoBot.

\paragrapht{Uncluttered-scene evaluation.}

We additionally evaluate NovaFlow in five trials of placing a blue cup on a red plate in an uncluttered scene.
For each trial, we generate four video candidates from the same initial observation and instruction using different seeds.
Two to three candidates show plausible contact, transport, and final placement.
We process these candidates through flow extraction and planning with occluded tracks enabled, then select one plan for execution.
Plans are obtained in all five trials, and four executions succeed.
The remaining trial stops with a Cartesian reflex.
Figure~\ref{fig:sup_novaflow_clean} shows the initial observation, generated-video frames, recovered flow and robot plan, and execution from one successful trial.

\paragrapht{Observed failure patterns.}
NovaFlow failures occur at several stages of the pipeline.
Generated videos can duplicate objects or change the instructed target or destination.
Occlusion and inconsistent object motion can prevent usable 3D flow extraction.
Thin-object examples also expose cases in which a visually plausible interaction cannot be converted into a feasible robot plan.
Even when grasping succeeds, pouring can fail because the container tilts during transport before reaching the destination.
NovaFlow produces no fully successful pours in the evaluated trials.

MolmoBot repeatedly selects the red block in some trials instructing it to manipulate another block.
Other observed failures involve collisions with occluding objects and contact with the table during grasping.

TAM executes its predicted action sequence without visual replanning.
If a grasp fails, the remaining plan is executed without adapting to the resulting scene state.

\section{Few-Shot Adaptation}
\label{supp:fewshot}

\paragrapht{Tasks and demonstration sets.}
Open Toolbox requires grasping a handle and opening a hinged lid.
Changes in the toolbox pose affect both the grasp and the opening trajectory.
Build Bridge requires grasping a long bar and placing it across two separate blocks, adapting both grasping and placement to the scene.

For each task, we collect two sets of ten real-world demonstrations.
The 10-Similar set contains similar initial configurations, while 10-Diverse varies object positions, orientations, and arrangements.
Task adaptation uses only the ten demonstrations in the corresponding set, without mixing in synthetic episodes.
Methods requiring track supervision use reliable pseudo tracks extracted with TrackEverything~\cite{jain2026trackeverything}.
The filtering procedure is described in Section~\ref{supp:forecasting}.

\paragrapht{Evaluation configurations.}
Demo uses layouts matching the demonstrations.
For Open Toolbox, Mod.\ and Large introduce moderate and large pose shifts.
Large shifts require changes to the opening trajectory as well as the handle grasp.
Build Bridge uses separate OOD configurations for the two training conditions.
The 10-Diverse OOD configurations introduce substantially larger changes in the positions and orientations of the bar and blocks.
The two OOD conditions therefore represent different evaluation difficulties.
Within each training and evaluation condition, all methods are evaluated on the same set of initial configurations.

\paragrapht{TAM adaptation.}
We initialize adaptation from the 15,000-step synthetic-training checkpoint and use the same three-stage procedure for both tasks.
\begin{enumerate}
    \item \textit{Motion adaptation.}
    We train for 300 steps with the action objective disabled, using a global batch size of eight clips across two nodes.

    \item \textit{Head fitting.}
    We cache the adapted latents and fit the action head with the backbone fixed, initializing from the pretrained TAM head.
    The ten-demonstration dataset is repeated 50 times, and the head is trained for six epochs with language conditioning.

    \item \textit{Joint adaptation.}
    We resume joint training for 200 steps, retaining the action coefficient of 0.1 in Eq.~\ref{eq:supp_joint_loss}.
\end{enumerate}
During Open Toolbox adaptation, the mask head remains frozen at its synthetic-training weights.

\paragrapht{Checkpoint and evaluation protocol.}
We use the final checkpoint of each training stage or baseline schedule.
Offline prediction evaluations on demonstrations excluded from training are used for diagnostic checks, not checkpoint selection.
The task-success counts in the main paper come from separate physical robot executions.

\paragrapht{DP.}
We train the LeRobot diffusion policy~\cite{chi2025diffusion} with a CNN--UNet action model.
Each camera uses an ImageNet-initialized ResNet18.
Images are letterboxed to $256\times256$ and randomly cropped to $224\times224$ during training.
The data rates are 15\,fps for Open Toolbox and 20\,fps for Build Bridge.
The policy uses two observation steps, an action horizon of 16, and an execution horizon of eight.
We use 100 DDPM inference steps and train for 50,000 steps with batch size 64 on one GPU.
The learning rate is $10^{-4}$ with cosine scheduling.

\paragrapht{DP3.}
We use the official DP3~\cite{ze20243d} implementation.
Point clouds are expressed in the robot base frame, cropped, and subsampled to 1,024 points by farthest-point sampling.
The state and action dimensions are 8 and 7, respectively.
The policy uses two observation steps, an action horizon of 16, an execution horizon of eight, and ten DDIM inference steps.
We train for 3,000 epochs with learning rate $10^{-4}$ and batch size 128 on one GPU.

\paragrapht{3PoinTr.}
We follow the released 3PoinTr~\cite{hung20263pointr} implementation, training the track model and policy in two stages from random initialization.
The initial point cloud contains 2,048 points with robot regions excluded, and TrackEverything supplies the corresponding track supervision.

The track model is trained for 4,500 epochs with learning rate $2\times10^{-4}$, weight decay $10^{-4}$, batch size 50, and seed 42.
During policy training, the track backbone is frozen and its output tokens are detached.
The four-query pooling module remains trainable together with the policy.
The policy uses point-cloud information, frozen track representations, and proprioception, with a flow-matching action head using ten inference steps.
It is trained for 6,000 epochs with learning rate $10^{-4}$, weight decay 0.01, and seed 123.
Policy training uses three GPUs with batch size 50 per GPU.

\paragrapht{$\mu_0$.}
For the policy comparison, we initialize from the released $\mu_0$~\cite{lee2026mu_0} model, keep its trace model frozen, and train only the action expert.
The inputs include an external RGB image letterboxed to $256\times256$, a wrist RGB image, and an 8-dimensional state.
The 7-dimensional action contains the TCP change to the next frame and the gripper command.
We use data sampled at 5\,fps, action chunks of length 16, and percentile-based action normalization to $[-1,1]$.
The action expert is trained for 3,000 steps with learning rate $10^{-4}$ and a global batch size of 64 across four GPUs.

\paragrapht{$\pi_{0.5}$.}
We initialize from the released $\pi_{0.5}$~\cite{intelligence2025pi_} base checkpoint provided by LeRobot and fully fine-tune the model, including the vision encoder and language backbone.
The external and wrist images are mapped to the base and wrist camera inputs.
The data rates are 15\,fps for Open Toolbox and 20\,fps for Build Bridge.
We use action chunks of length 50, quantile normalization, and bfloat16 training.

Training runs for 5,000 steps with global batch size 32 across four GPUs.
AdamW uses peak learning rate $2.5\times10^{-5}$, weight decay 0.01, betas $(0.9,0.95)$, and gradient clipping at 1.0.
We retain the LeRobot schedule with 1,000 warmup steps and cosine decay toward $2.5\times10^{-6}$ over a nominal 30,000-step schedule.

No method uses held-out data for early stopping. After training on 10-Similar, all five baselines reach 5/5 on the Open Toolbox Demo layout, which indicates that they are adequately trained on the demonstrated configurations.

\paragrapht{Success criteria.}
Each condition contains five physical trials.
We report full-success counts and list partial successes separately.
For Open Toolbox, success requires opening the lid sufficiently to reveal the contents.
Grasping the handle without opening the lid to this extent receives partial credit.
For Build Bridge, success requires the bar to remain supported across both blocks.
A placement supported by only one block receives partial credit.
Executions that do not meet either condition are failures.

\paragrapht{Qualitative comparisons.}
Successful TAM executions adjust the grasp and subsequent motion to the new layout.
Representative baseline failures continue toward a demonstrated location or direction after the object placement changes, sometimes reaching into an empty region.
These examples complement the success counts by showing whether the learned movement changes with the scene.

\section{Motion Forecasting Evaluation}
\label{supp:forecasting}

We evaluate spatial generalization in predicted scene motion on the same tasks as the few-shot execution evaluation.

\subsection{Evaluation Protocol}

\paragrapht{Data and models.}
We evaluate TAM, 3PoinTr, and $\mu_0$ adapted with 10-Diverse on ten OOD demonstrations per task, none of which are used for training.
For $\mu_0$, we additionally fine-tune the Trace Expert Layers from the released model for 1,500 steps with batch size 16 on one GPU.
The trace supervision is constructed from TrackEverything pseudo 3D trajectories extracted from the same training demonstrations.
This training is separate from the action-expert training used in the policy comparison.

\paragrapht{Reference trajectories and evaluation points.}
We use reliable TrackEverything trajectories as pseudo ground truth.
Candidate tracks must satisfy the following conditions.
\begin{itemize}
    \item The visibility probability exceeds 0.5 in at least 60\% of the frames.
    \item Among frames with both a visible track and valid sensor depth, at least 80\% have a depth discrepancy below
    $\max(0.02\,\mathrm{m},0.03z)$, where $z$ denotes depth.
    \item Displacement between successive tracking strides does not exceed 8\,cm.
    \item For Open Toolbox handles, the median rigid-alignment residual of the handle points is below 1\,cm.
\end{itemize}
We exclude gripper query points and episodes whose final TrackEverything object center differs by more than 10\,cm from the object position in the robot-record-based episode export.
These filters use reference data rather than model predictions.

Evaluation points lie within the initial object mask, are initially visible, and have valid trajectory coordinates throughout the episode.
We erode the mask by seven pixels for Build Bridge and three pixels for Open Toolbox, remove points more than 30\,cm from the median initial 3D position, and select 12 points by 3D farthest-point sampling.
Predicted points are matched to the nearest TrackEverything reference point within four pixels in the initial image.
\begin{table*}[t!]
\centering
\caption{
    \textbf{Motion forecasting over a common evaluation interval
    (cm, $\downarrow$).}
    We use the same predictions and ten evaluation episodes per task
    as Table~2 of the main paper.
    While the main-paper table evaluates each method over its native
    prediction interval, here all methods are evaluated only up to
    the end of the $\mu_0$ prediction in each episode.
    TAM and 3PoinTr predictions are truncated to this interval,
    with linear interpolation at its endpoint,
    and all four metrics are recomputed.
    The $\mu_0$ results remain unchanged apart from rounding.
    Bold indicates the lowest error in each column.
}
\begingroup
\small
\setlength{\tabcolsep}{0.4pt}
\setlength{\heavyrulewidth}{0.6pt}
\setlength{\lightrulewidth}{0.35pt}
\setlength{\cmidrulewidth}{0.25pt}
\renewcommand{\arraystretch}{0.9}
\setlength{\extrarowheight}{0pt}

\begin{tabularx}{\textwidth}{
    @{}
    p{.16\linewidth}
    *{4}{>{\centering\arraybackslash}X}
    @{\hspace{9pt}}
    *{4}{>{\centering\arraybackslash}X}
    @{}
}
\toprule

\multirow{2.3}{*}{Method}
& \multicolumn{4}{c}{\textbf{Open Toolbox}}
& \multicolumn{4}{c}{\textbf{Build Bridge}} \\
\cmidrule(lr){2-5}
\cmidrule(lr){6-9}

& \textcolor{black!70}{ADE}
& \textcolor{black!70}{FDE}
& \textcolor{black!70}{DTW}
& \textcolor{black!70}{Center}
& \textcolor{black!70}{ADE}
& \textcolor{black!70}{FDE}
& \textcolor{black!70}{DTW}
& \textcolor{black!70}{Center} \\
\midrule

3PoinTr~\cite{hung20263pointr}
& 4.61 & 9.89 & 0.72 & 9.77
& 8.59 & 16.83 & 5.77 & 14.75 \\

$\mu_0$~\cite{lee2026mu_0}
& 5.47 & 15.50 & 1.44 & 15.48
& 5.21 & 11.36 & 3.56 & 9.38 \\

\midrule

\textbf{TAM}
& \textbf{1.84} & \textbf{4.12} & \textbf{0.52} & \textbf{3.83}
& \textbf{4.65} & \textbf{9.31} & \textbf{3.40} & \textbf{7.06} \\

\bottomrule
\end{tabularx}

\endgroup
\label{tab:supp_track_common_horizon}
\end{table*}

\paragrapht{Temporal correspondence.}
We map each model's prediction steps to demonstration timestamps according to its output representation.
\begin{itemize}
    \item \textit{TAM} predicts 22 slots.
    Each slot is associated with the timestamp whose recorded TCP position is nearest to the predicted TCP position at that slot.

    \item \textit{$\mu_0$} predicts 32 path-based trace samples.
    Each sample is associated with a TrackEverything timestamp by matching the corresponding ground-truth trace point to the reference trajectory while preserving temporal order.

    \item \textit{3PoinTr} predicts ten keyframes, which are mapped to uniformly spaced timestamps on the TrackEverything frame grid, following its training construction.
\end{itemize}
At each timestamp, we use the nearest reference frame and evaluate only points visible in the reference.
These correspondences are used for trajectory evaluation and do not impose a fixed execution timing on the policy.

\subsection{Metrics and Evaluation Intervals}

\paragrapht{Metrics.}
ADE averages Euclidean point errors over the evaluated prediction steps, excluding the initial step.
FDE measures the mean point error at the final evaluated timestamp, while Center measures the distance between the predicted and reference object centers at that timestamp.
For Open Toolbox, the evaluated geometry corresponds to the handle.

DTW aligns each predicted 3D point sequence with its reference trajectory over the evaluated interval.
We use up to 100 uniformly sampled reference frames, retaining visible observations.
The local cost is 3D Euclidean distance, with diagonal, horizontal, and vertical transitions.
The accumulated cost is divided by the alignment-path length and averaged over points.
All errors are reported in centimeters and averaged over ten episodes per task.

\paragrapht{Interpretation.}
Each demonstration provides one reference trajectory, although different motions may accomplish the same task.
Changes in lift height or approach path can therefore increase path errors without necessarily implying task failure.
ADE depends on both spatial accuracy and the specified temporal correspondence.
DTW reduces sensitivity to motion timing but still penalizes spatial path differences.
FDE and Center complement these measures by assessing endpoint accuracy independently of the intermediate path.
Center alone does not assess object orientation or placement stability, so trajectory metrics are interpreted together with execution results.
The estimated reference trajectories also limit the interpretation of small numerical differences.

\paragrapht{Prediction intervals.}
TAM and 3PoinTr predict through the demonstrated interaction.
For $\mu_0$, trace conversion with the interval setting of 0.05 produces approximately 38 to 48 future samples, while the training targets retain the first 32.
Its prediction therefore covers approximately 70 to 85\% of demonstration time, averaging around 83\% for Build Bridge and 75\% for Open Toolbox.
In the main-paper evaluation, each method is evaluated over its own prediction interval.
FDE and Center consequently refer to the forecast endpoint, which does not necessarily coincide with task completion.

\subsection{Forecasting Results}

\paragrapht{Comparison over a common interval.}
We additionally evaluate all methods up to the same endpoint in each episode, defined by the end of the $\mu_0$ prediction.
For TAM and 3PoinTr, we linearly interpolate between the predictions surrounding this timestamp and include the interpolated position as the final prediction.
We recompute all four metrics from the same predictions and evaluation episodes used in Table~\ref{tab:track_quality} of the main paper, retaining each method's temporal correspondence and prediction sampling.
The main-paper table evaluates each method over its own prediction interval, while Table~\ref{tab:supp_track_common_horizon} uses the shared interval.
This changes the reported TAM and 3PoinTr errors, while the $\mu_0$ values are unchanged apart from rounding.

Table~\ref{tab:supp_track_common_horizon} shows that TAM achieves the lowest errors across all four metrics on both tasks over the common interval.
For Build Bridge, its ADE decreases from 5.63 to 4.65\,cm and DTW from 4.24 to 3.40\,cm when restricted to this interval.
Both are lower than the corresponding $\mu_0$ errors of 5.21 and 3.56\,cm.
This change in relative ranking shows that prediction coverage affects the path-error comparison.
Together with the lower FDE and Center errors, these results support TAM's ability to adapt predicted motion and endpoint positions to unseen scene configurations.

\paragrapht{Pose visualization and execution.}
Figure~5 of the main paper visualizes the predicted trajectories, with final object poses additionally shown for Build Bridge.
These poses are obtained by Kabsch alignment between corresponding initial and predicted object points.
This visualization relates the predicted motion and final placement to the initial scene geometry.

Together with the strongest few-shot execution results, these findings support spatial generalization in both scene-motion prediction and robot action generation.
The forecasting and execution evaluations use separate episodes and provide complementary evidence.
Trajectory errors assess agreement with demonstrated motion, while real-robot trials establish whether the predicted actions complete the task.

\section{Joint Learning Ablation}
\label{supp:joint_ablation}

\paragrapht{Training strategies.}
All variants start from TrackCraft3R and use the same model architecture and synthetic manipulation data.
The pretrained backbone and tracker LoRA remain frozen, while the new shared LoRA and task heads are trainable.
Mask and attention-grounding supervision are identical across the strategies, with coefficients 0.5 and 0.1, respectively.

\begin{itemize}
    \item \textit{Action-only} uses action and grounding supervision throughout manipulation training.
    It omits track and visibility supervision.
    The optimizer is restarted at 5,000 steps to match the training-stage boundary.

    \item \textit{2-stage} first learns motion forecasting for 5,000 steps.
    After head fitting, it updates the shared representation and action head using action and grounding supervision without retaining motion supervision.

    \item \textit{Joint} shares the 5,000-step motion checkpoint with 2-stage and retains the joint objective in Eq.~\ref{eq:supp_joint_loss} during subsequent action learning.
\end{itemize}

The manipulation-training data order and amount are matched across the schedules.
Training continues to 15,000 steps, while the main-paper learning curves show the interval through 10,000 steps.
The comparison with Action-only evaluates the contribution of motion supervision during manipulation training.
The comparison with 2-stage evaluates whether retaining that supervision during action learning provides a benefit beyond motion pretraining.

\paragrapht{Grounding and execution.}
We evaluate twenty physical trials, with five trials in each of four conditions.
These are red block to blue bowl, red block to red bowl, white block to blue bowl, and blue block to blue bowl with a blue cup distractor.
Success requires completing the instructed pick-and-place.
Partial outcomes are counted as failures in this binary evaluation.
Action-only, 2-stage, and Joint succeed in 5, 11, and 19 trials, respectively.

Action-only frequently fails to distinguish the instructed destination, and its destination mask can activate both bowls despite a color-specific instruction.
The 2-stage variant improves destination selection but remains vulnerable to the cup distractor and low-contrast white targets.

\paragrapht{Forecasting during action learning.}
We evaluate Joint and 2-stage on the same 400 held-out synthetic samples after their shared 5,000-step checkpoint.
Object, gripper, and robot-arm ADE are measured separately.
Table~\ref{tab:supp_ade_changes} summarizes the changes between 8,000 and 10,000 steps, complementing the learning curves from the shared 5,000-step checkpoint in the main paper.

\begin{table}[t]
\centering
\caption{
\textbf{Forecasting changes during action learning.}
Relative changes in ADE from 8,000 to 10,000 training steps
on 400 held-out synthetic samples.
Negative values indicate reduced error.
Changes are rounded to the nearest percent.
}
\label{tab:supp_ade_changes}
\small
\setlength{\tabcolsep}{5pt}
\begin{tabular*}{\columnwidth}{
    @{\extracolsep{\fill}}
    lrrr@{}
}
\toprule
Strategy & Object & Gripper & Arm \\
\midrule
2-stage & $+26\%$ & $+14\%$ & $+19\%$ \\
Joint   & $-16\%$ & $-7\%$  & $-6\%$ \\
\bottomrule
\end{tabular*}\vspace{-10pt}
\end{table}

Over this interval, forecasting errors decrease under Joint and increase under 2-stage across all three regions.
Together with the execution results, this supports retaining motion supervision while adapting the shared representation for action prediction.

\begin{table*}[t]
\centering
\caption{
\textbf{Action head ablations.}
Lower errors are better.
Bold indicates the lowest error among learned variants.
The oracle uses ground-truth gripper tracks without training or learned residual correction and is reported separately as a reference.
Dashes indicate quantities not evaluated.
}
\label{tab:head_ablation}
\small
\setlength{\tabcolsep}{7pt}
\begin{tabular}{@{}lcccc@{}}
\toprule
Variant
& \shortstack{Grasp position\\(cm) $\downarrow$}
& \shortstack{Placement position\\(cm) $\downarrow$}
& \shortstack{Trajectory position\\(cm) $\downarrow$}
& \shortstack{Grasp rotation\\($^\circ$) $\downarrow$} \\
\midrule
w/o direct motion readout
& 7.48 & 7.80 & 9.05 & 19.1 \\
w/o point geometry
& 4.62 & 4.78 & 7.21 & 19.7 \\
Direct position regression
& 8.20 & 7.02 & 7.96 & 18.8 \\
Kabsch + residual
& 7.65 & 6.85 & 8.52 & 38.3 \\
\midrule
\textbf{TAM (full)}
& \textbf{4.21} & \textbf{4.04} & \textbf{5.79} & \textbf{14.9} \\
\midrule
Kabsch oracle (GT tracks, no training)
& 1.2 & --- & --- & 4.0 \\
\bottomrule
\end{tabular}
\end{table*}
\begin{figure*}[!t]
    \centering
    \includegraphics[width=\textwidth]{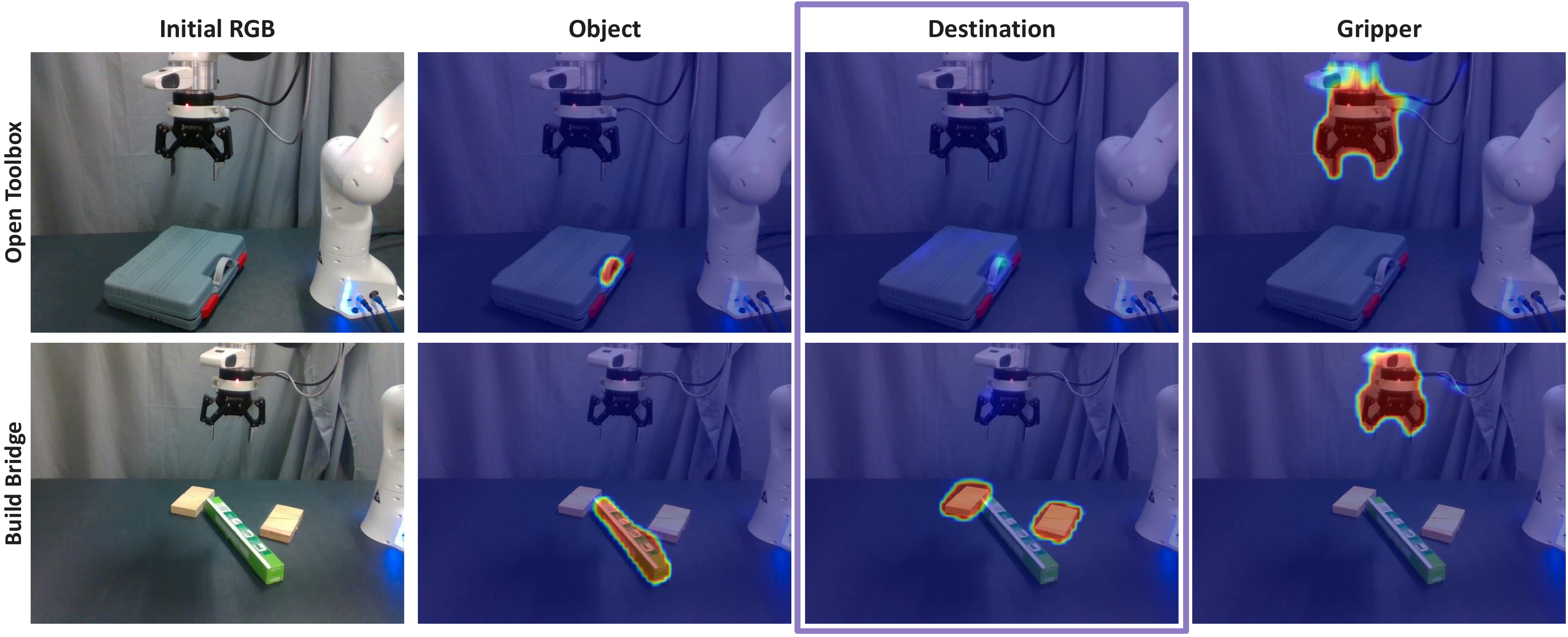}
    \caption{
        \textbf{Task-dependent geometric cues.}
        Initial observations and predicted object, destination, and gripper masks.
        Purple boxes highlight the destination predictions.
        (top) For Open Toolbox, destination responses are weak and overlap the handle, without identifying a separate placement region.
        (bottom) For Build Bridge, the destination mask covers both supporting blocks.
        These examples illustrate how the point groups accommodate interactions beyond placing one object at a separate destination.
    }
    \label{fig:sup_mask_viz}
\end{figure*}

\section{SimplerEnv Evaluation}
\label{supp:simpler}

\paragrapht{Environment and episodes.}
We evaluate TAM on the ManiSkill3 Bridge digital-twin environment with the WidowX embodiment in SimplerEnv~\cite{li2024evaluating}.
The evaluation includes the Spoon, Carrot, Stack, and Eggplant tasks.
Each task contains 24 episodes using the seeds and episode identifiers from the official evaluation script.
Task success is determined by the environment's success signal.
No benchmark-specific training is performed.

\paragrapht{Inputs and instructions.}
TAM receives simulator-provided RGB-D observations and camera calibration.
Images with width 640 are padded to width 832 rather than resized horizontally.
The resulting input resolution is $480\times832$.
We express the task instruction using the training template
\emph{Pick up X and place it in or on Y},
with the task-specific object and destination.
These instructions differ from the original benchmark wording.

\paragrapht{Action execution.}
TAM predicts TCP poses and gripper commands for 22 prediction slots from the initial observation.
The predicted poses serve as execution keyframes and are followed open-loop.
Predicted TCP poses are transformed into the robot base frame.
The controller receives end-effector delta commands comprising translation and XYZ Euler rotation at 5\,Hz.
Each control step is limited to 3\,cm of translation and 0.25\,rad of rotation.
Execution advances to the next keyframe when the TCP is within 1.5\,cm of the target position or after six control steps.
The gripper command changes at keyframe arrival and is held for two control steps.

\paragrapht{Transfer conditions and results.}
Synthetic manipulation training uses a Franka FR3 with a Robotiq gripper, while evaluation uses WidowX.
Carrots and eggplants are not manipulated during training, baskets and towels are not used as placement targets, and stacking is absent from the training tasks.
Across the four tasks, TAM achieves an average success rate of 32.3\% and an average grasp rate of 72.9\%.
Carrot-to-Plate reaches 79.2\% success.

The main table distinguishes policies trained on Bridge data, the modular SoFar pipeline, and models trained on out-of-domain synthetic data.
The MolmoBot-Img entry is separately reported on SIMPLER-DROID with FR3 and is marked accordingly.
It is not a WidowX evaluation under our rollout setup.

\section{Action Head Ablations}
\label{supp:head_ablation}

\paragrapht{Evaluation protocol.}
We evaluate TCP predictions on the same 400 held-out synthetic samples used for the forecasting evaluation in Section~\ref{supp:joint_ablation}.
All learned variants, including the complete head, use the same training data, 15,000-step schedule, head-fitting procedure, and evaluation episodes.
We report TCP position errors at grasp and placement, trajectory position error, and TCP rotation error at grasp.
Position errors are reported in centimeters and rotation errors in degrees.
These are prediction errors rather than physical task-success rates.

\paragrapht{Variants.}
We compare the complete head with four variants:
\begin{itemize}
    \item \textit{Without direct motion readout} removes track and visibility latents from the point tokens.
    Mask-based point selection and initial geometry remain, testing the contribution of directly reading forecast latents.

    \item \textit{Without point geometry} removes the initial pointmap latents and geometric descriptors from the point tokens.
    The initial point coordinates remain available to the reference-based position output, and all other inputs are unchanged.

    \item \textit{Direct position regression} replaces the weighted combination of initial point positions and a predicted offset with direct TCP position regression.

    \item \textit{Kabsch + residual} reconstructs TCP poses from decoded gripper tracks using Kabsch alignment and applies a learned residual correction.
    This tests reconstruction from explicit tracks against the learned latent readout.
\end{itemize}

\paragrapht{Motion and geometry readout.}
Table~\ref{tab:head_ablation} shows that the complete head achieves the lowest error among the learned variants across all four metrics.
Removing direct motion readout produces the largest placement and trajectory errors, indicating that forecast latents contribute information beyond the retained geometry and mask-based point selection.
Removing point geometry also increases all four errors.
Direct position regression produces the largest grasp-position error, supporting the use of initial point positions as spatial references for TCP prediction.

\paragrapht{Latent readout and track reconstruction.}
Kabsch reconstruction with a learned residual has a grasp-rotation error of $38.3^\circ$, compared with $14.9^\circ$ for the complete head.
To test whether accurate gripper tracks can support TCP pose reconstruction, we additionally apply Kabsch to ground-truth tracks without training or learned residual correction.
This oracle achieves a grasp-position error of 1.2\,cm and a grasp-rotation error of $4.0^\circ$.
Thus, accurate tracks support pose reconstruction in this evaluation, while the learned latent readout performs better than the tested reconstruction approach using predicted tracks.

\subsection{Task-Dependent Geometric Cues}
\label{supp:geometric_cues}

Figure~\ref{fig:sup_mask_viz} illustrates how the point groups provide geometric context beyond pick-and-place.

Open Toolbox requires a hinged opening motion without a separate placement destination.
In Figure~\ref{fig:sup_mask_viz}(top), destination probabilities are low, leaving only a small number of points above the selection threshold.
These points lie on the handle also selected by the object mask.

In Figure~\ref{fig:sup_mask_viz}(bottom), the destination mask covers both supporting blocks, providing geometry for a destination defined by two objects.
These examples show that the destination group can overlap the manipulated region or span multiple objects, without requiring a fixed pick-and-place structure with a separate destination object.

\section{LIBERO and LIBERO-PRO Evaluation}
\label{supp:libero}
\begin{table}[!t]
\centering
\caption{
\textbf{LIBERO-Spatial and LIBERO-PRO.}
Success rates (\%) over 500 episodes per condition.
Benchmark-specific training uses only LIBERO-Spatial data.
TAM and GAM use RGB and depth observations, while the other baselines use RGB.
Avg.\ is the mean over the four PRO perturbations.
Bold indicates the highest score in each column.
}
\label{tab:sup_libero_spatial}

\begingroup
\small
\setlength{\tabcolsep}{3pt}
\renewcommand{\arraystretch}{1.05}

\begin{tabular}{@{}lcccccc@{}}
\toprule
\multirow{2.3}{*}{Method}
& \multirow{2.3}{*}{Spatial}
& \multicolumn{5}{c}{LIBERO-PRO} \\
\cmidrule(l){3-7}
& & Lan. & Object & Position & Task & Avg. \\
\midrule

OpenVLA~\cite{kim2024openvla}
& 84.2 & 62.4 & 86.2 & 0.0 & \textbf{46.8} & 48.9 \\

$\mu_0$~\cite{lee2026mu_0}
& 94.0 & 77.8 & 85.8 & 6.4 & 31.4 & 50.4 \\

FastWAM~\cite{yuan2026fast}
& 96.8 & 67.0 & 95.6 & 0.0 & 30.6 & 48.3 \\

FasterWAM~\cite{ma2026faster}
& 97.4 & 95.0 & 95.2 & 7.0 & 39.0 & 59.1 \\

GAM~\cite{han2026geometric}
& 97.8 & \textbf{95.8} & \textbf{96.4} & 4.0 & 0.0 & 49.1 \\

\midrule

\textbf{TAM}
& \textbf{98.0} & 75.0 & 94.2 & \textbf{50.8} & 31.6 & \textbf{62.9} \\

\bottomrule
\end{tabular}
\endgroup
\end{table}

\paragrapht{Evaluation setup.}
We evaluate TAM on LIBERO-Spatial~\cite{liu2023libero} and its corresponding LIBERO-PRO~\cite{zhou2025libero} perturbations in language, objects, positions, and tasks.
We focus on LIBERO-Spatial to test whether learned interactions transfer to changes in object layout.
The Position condition exchanges object locations.
For the comparison in Table~\ref{tab:sup_libero_spatial}, benchmark-specific training uses only LIBERO-Spatial demonstrations, with no additional training on PRO conditions.
Each evaluation condition contains 500 episodes.
TAM uses the benchmark's $256\times256$ RGB observations and simulator-provided depth, formatted on a $480\times832$ input canvas.
GAM also uses depth, while the other baselines use RGB observations.
\begin{figure*}[!t]
    \centering
    \includegraphics[width=\textwidth]{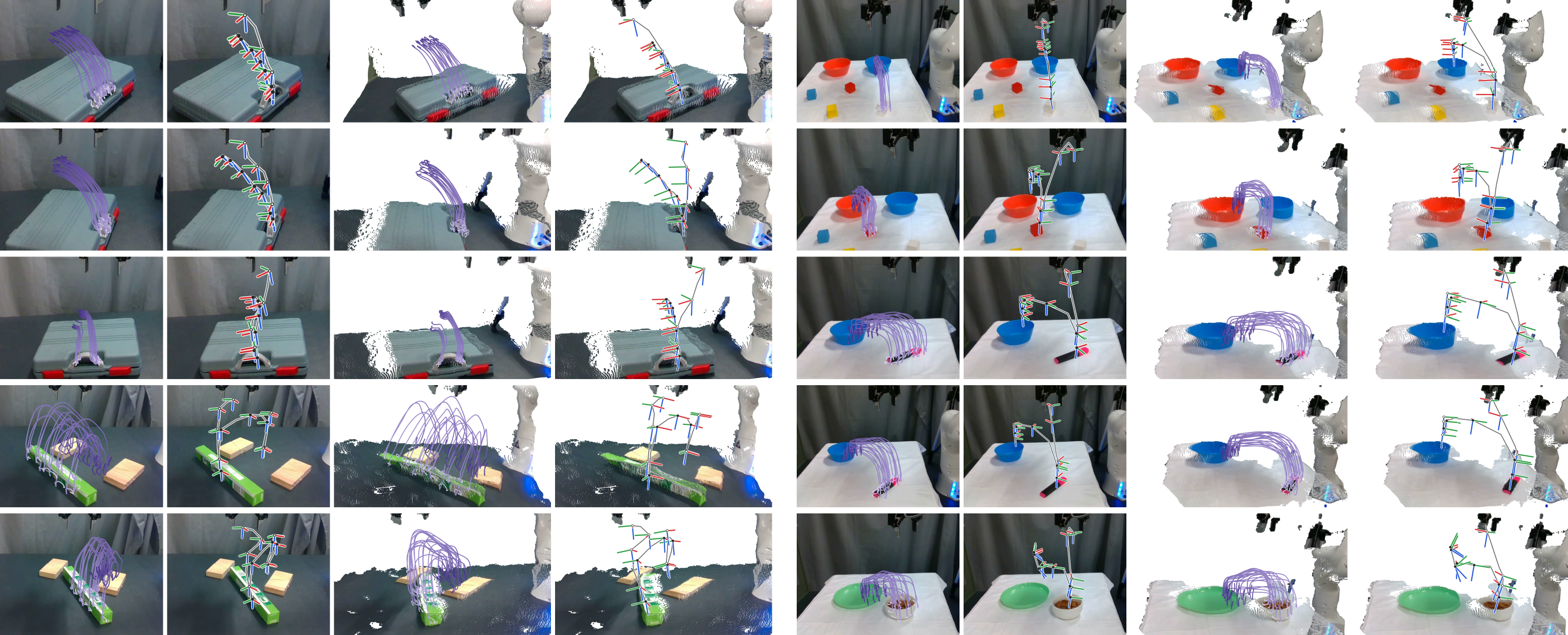}
    \caption{
        \textbf{Additional track and action predictions.}
        2D and 3D visualizations of predicted scene tracks and TCP plans for zero-shot and few-shot real-world tasks.
        Both outputs are decoded from shared motion latents conditioned on the initial observation and task instruction.
    }
    \label{fig:sup_viz}
\end{figure*}

\paragrapht{TAM adaptation.}
We initialize TAM from the 15,000-step synthetic-training checkpoint and adapt it using all 500 LIBERO-Spatial demonstrations, comprising 50 demonstrations for each of ten tasks.
Training runs for 1,500 steps with a configured global batch size of eight clips across eight GH200 GPUs.
We update the rank-128 attention LoRA parameters, learnable future latents, mask head, and action head, while keeping the base DiT weights, pretrained tracker LoRA, VAEs, and umT5 text encoder frozen.
We use AdamW with a constant learning rate of $10^{-4}$, reduced to $3\times10^{-5}$ for the action head, gradient clipping at 1.0, and no warmup.
Motion forecasting and action prediction are trained jointly.

\paragrapht{Training annotations.}
We use the original instructions stored in the LIBERO demonstrations.
As in Pri4R~\cite{kim2026pri4r}, we use simulator geometry to construct dense 3D point-track supervision.
These trajectory annotations are used only for training.
At inference, TAM uses the initial RGB-D observation, instruction, and robot state.
Each valid initial depth pixel is back-projected into 3D, attached to its associated body, and propagated through the demonstration using that body's poses.
Visibility requires agreement with the rendered depth and segmentation.
For training mask annotations, the destination body is identified from the instruction's placement phrase, and the manipulated object is selected as the remaining scene-object body with the largest displacement between the initial and final frames.
Gripper masks are obtained from the gripper links.

\paragrapht{Baseline training.}
OpenVLA~\cite{kim2024openvla} uses its official LIBERO-Spatial checkpoint.
Our result of 84.2\% is close to its reported performance of $84.7\pm0.9$\%.
GAM~\cite{han2026geometric} uses its released LIBERO-Spatial checkpoint and evaluation code.
FastWAM~\cite{yuan2026fast} and FasterWAM~\cite{ma2026faster} follow their released training recipes, with the training data restricted to Spatial instead of all four LIBERO suites.
For $\mu_0$, we adapt its released training code for RoboCasa~\cite{nasiriany2024robocasa} to LIBERO-Spatial, keeping the pretrained trace model frozen and training only the action expert.
We use a global batch size of 256, 1,000 warmup steps, and 9,700 training steps.

\paragrapht{Inference protocol.}
We retain the baselines' released action-execution schedules.
FastWAM and FasterWAM use ten denoising steps and replan every ten environment steps.
$\mu_0$ executes eight actions from each 16-step chunk before replanning, while OpenVLA predicts and executes one action per step.
TAM predicts the full action sequence once per episode.

\paragrapht{Generalization under perturbations.}
Table~\ref{tab:sup_libero_spatial} shows that TAM achieves the highest success rate on the standard Spatial suite and the highest average across the four PRO perturbations.
The strongest advantage appears under Position.
Although several baselines approach TAM on the standard suite, their success rates fall to at most 7.0\% when object positions are exchanged, compared with 50.8\% for TAM.
GAM also uses depth and achieves 4.0\% under Position, so depth input alone does not account for the gap.
This result complements the real-world few-shot evaluation by showing that TAM can perform learned interactions under changed scene layouts.

Some baselines achieve higher scores on Language, Object, and Task, while TAM's Object score is within 2.2 percentage points of the best method.
Language and Task perturbations remain more challenging, and the overall advantage is driven primarily by performance under spatial rearrangement.

\paragrapht{Inference time.}
All timings are measured on a single NVIDIA GH200.
TAM predicts the full horizon in one model call taking 4.9\,s, comparable to the cumulative model inference time per episode of $\mu_0$, FastWAM, and FasterWAM, which ranges from 4.4 to 6.0\,s.
TAM has a longer delay before the first action, while these closed-loop baselines require at most 0.6\,s per model call.

\section{Additional Qualitative Results}
\label{supp:qualitative}

Figure~\ref{fig:sup_viz} presents additional scene-track and TCP-plan predictions for zero-shot and few-shot real-world tasks.
Both outputs are predicted from the same initial observation through the shared motion representation.
The visualizations complement the execution results by showing the anticipated scene motion and corresponding robot plans in relation to the initial scene geometry.

{
    \small
    \putbib
}

\end{bibunit}

\end{document}